\documentclass{ieeeaccess}

\makeatletter
\def\headerlogo{}
\def\headerlogoall{}
\makeatother

\usepackage{amsmath,amssymb,amsfonts}
\usepackage{graphicx}
\usepackage{textcomp}

\usepackage{multirow}%
\usepackage{amsthm}%
\usepackage{mathrsfs}%
\usepackage{xcolor}%
\usepackage{manyfoot}%
\usepackage{booktabs}%
\usepackage{listings}%
\usepackage{subcaption}
\usepackage[numbers,sort&compress]{natbib}
\usepackage{url}
\usepackage{float}

\usepackage[hidelinks]{hyperref}

\usepackage{bm}
\makeatletter
\AtBeginDocument{\DeclareMathVersion{bold}
\SetSymbolFont{operators}{bold}{T1}{times}{b}{n}
\SetSymbolFont{NewLetters}{bold}{T1}{times}{b}{it}
\SetMathAlphabet{\mathrm}{bold}{T1}{times}{b}{n}
\SetMathAlphabet{\mathit}{bold}{T1}{times}{b}{it}
\SetMathAlphabet{\mathbf}{bold}{T1}{times}{b}{n}
\SetMathAlphabet{\mathtt}{bold}{OT1}{pcr}{b}{n}
\SetSymbolFont{symbols}{bold}{OMS}{cmsy}{b}{n}
\renewcommand\boldmath{\@nomath\boldmath\mathversion{bold}}}
\makeatother

\def\BibTeX{{\rm B\kern-.05em{\sc i\kern-.025em b}\kern-.08em
    T\kern-.1667em\lower.7ex\hbox{E}\kern-.125emX}}

\begin{document}

\history{}
\doi{}

\title{Ancient stone inscription character recognition using machine learning}
\author{\uppercase{Miguel Arana-Catania}\authorrefmark{1},
\uppercase{Simona Stoyanova}\authorrefmark{1}, AND \uppercase{Jonathan R.W. Prag}\authorrefmark{1}}

\address[1]{University of Oxford, UK}

\markboth
{Ancient stone inscription character recognition using machine learning}
{Ancient stone inscription character recognition using machine learning}

\corresp{Corresponding author: Simona Stoyanova (e-mail: simona.stoyanova@classics.ox.ac.uk).}

\begin{abstract}
This work evaluates a wide selection of recent machine learning models for character recognition in ancient stone inscriptions. Our comparison includes 27 different machine learning models, including convolutional neural networks and transformer-based models. The study was carried out on a highly challenging real-world dataset comprising images with a wide range of quality and conditions (lighting, perspective, scale, etc.) and with partial annotations. The inscriptions are from ancient stones on the island of Sicily and include Greek and Latin characters. The machine learning models trained in this project achieve F1 scores of 0.73 and 0.76 for the tasks of character detection and classification, respectively.
\end{abstract}


\titlepgskip=-21pt

\maketitle

\section{Introduction}\label{intro}

The rapid evolution of machine learning models for computer vision is enabling us to approach the study of the past in a unique way \citep{nockels2024implications}. In particular, in the field of palaeography, it is becoming increasingly easier to process images of ancient texts to reconstruct the text depicted in them. This significantly enhances our ability to study ancient languages \citep{sommerschield2023machine}. 
In this work, we will specifically examine the use of computer vision models for the recognition and type-based classification of Greek and Latin characters in ancient stone inscriptions from the island of Sicily \citep{noel2026crossreads,prag2026isicily,prag2021isicily}.

However, despite the developments mentioned, when carrying out these processes, we commonly encounter two obstacles. First, the quality of the source images is often limited. The available images tend to vary greatly in terms of scale, lighting, photographic quality, etc. Most images are taken inside a museum, so apart from differing lighting conditions, we often see multiple objects with writing on them, together with the modern museum labels.   This poses a problem for machine learning systems, as they require large amounts of homogeneous data to learn the required tasks, and their accuracy is directly related to the quality of the data used. Second, machine learning models are evolving faster than researchers without domain expertise can keep up with, making it difficult to compare models and determine which methodologies to apply in each case. Quite apart from the issues with image quality, these inscriptions are complex documents with high variation in attested letter forms, beyond the level of character recognition. A single alphabetic character may have multiple levels of variation in its shape and structure. The use of such multifaceted variants both across a corpus and within one document (plus, their co-occurrence with significant variants of other characters), poses a more complex classification question which stems from the very nature of the material.

In this project, we address these issues by comparing a wide selection of the most relevant machine learning models from recent years, including both convolutional neural networks and transformer-based models. This study is carried out on a dataset that accurately reflects the common real-world challenges in this field. Our dataset contains a limited number of images, which are highly variable and feature partial annotations.

\section{Related work}\label{related}

In this section, we present related work on the localisation and classification of characters in ancient inscriptions in stone and other materials using machine learning. Starting with studies of Greek inscriptions, it is worth mentioning the work of \citet{sfikas2024bessarion}, who presented a challenging dataset of Byzantine-era Medieval Greek inscriptions. The baseline evaluation of the dataset used a sparse R-CNN model. A similar dataset and another evaluation of a CNN approach were published by \citet{swindall2021exploring}. Focusing on the recognition of Greek letters on papyri, \citet{mohammed2024detection} evaluated the use of a Faster R-CNN model for the task. They evaluated their model on the ICDAR 2023 competition dataset \citep{seuret2023icdar}.

Another experiment with Ancient Greek inscriptions was undertaken on a collection of paper impressions (so-called squeezes) by \citet{howe2025character}. Using paper impressions removes issues of lighting quality and the variation of photography conditions; however, the researchers worked with two images taken from different light directions per document to create additional shadow angles for the more shallow surfaces of the squeezes. They evaluated the use of traditional Optical Character Recognition (OCR) methods, document processing algorithms (CNNs), scene text detection (DBNet and YOLOv8) and finally a hybrid approach of separate models for recognition and classification.

Working on a different type of inscriptions, \citet{cobanoglu2024sign} applied neural networks to localise and classify characters in cuneiform tablets. They applied two-stage (FCENet + EfficientNet) and single-stage (Deformable DETR) models. They obtained F1 score results of 0.73 with the former, but did not report comparable results with the second architecture. \citet{yugay2024stylistic} classified cuneiform signs using convolutional neural networks. They compared several ResNet variants with GoogLeNet, obtaining the best results with ResNet101. Earlier works on cuneiform character recognition were produced by \citet{mostofi2014intelligent} and \citet{dencker2020deep}.

On ancient Egyptian hieroglyphs, \citet{barucci2021deep} explored different CNN architectures (ResNet-50, Inception-v3, Xception, as well as their own proposal, Glyphnet) to classify them. \citet{fuentes2025ocr} proposed a semi-automated transcription tool for ancient Egyptian hieroglyphs. They explored several methods for the character classification stage of the tool: traditional machine learning with an SVM; a CNN that outputs the class; and a CNN that generates embeddings for similarity-based classification against class prototypes. Their last method obtained the best results on their dataset.

Other relevant works on character recognition include \citet{vidal2024detecting}, which studied the detection and classification of medieval Armenian inscriptions and graffiti. They used a dataset with a wide variation in quality and type, representing real-world database challenges. They applied YOLO v8 for the character detection phase, and two approaches for the classification phase: a Siamese network using a ResNet50 CNN and a DeiT Vision Transformer. The ViT approach produced the best results in their experiments. \citet{marinai2021location} applied a Mask R-CNN to localise graphemes in mediaeval manuscripts. \citet{zheng2024ancient} compared a wide variety of CNN and transformer-based models for ancient Chinese character recognition. Besides their own model, their best result was obtained using the Swin-Transformer model SwinT‑v2. \citet{imboden2025open} proposed an open-source workflow for handwritten character recognition using the Transformer-based TrOCR model. For Tamil inscriptions, \citet{magrina2020convolution}, \citet{murugan2024ancient}, and \citet{ezhilarasi2023recognition} used convolutional and other neural networks to recognise Tamil characters inscribed on stone. The accuracy rates they report are obviously not applicable to other datasets. For a recent review on Tamil inscription character recognition, see \citet{krithiga2023ancient}.

Some authors applied a slightly different technical approach to the use of machine learning models for these tasks. \citet{liu2022one} performed classification of single characters. Their model does not directly output the character's class, but instead the similarity to a pre-selected character, from which the class can be inferred (a method called one-shot classification). For this approach, they used a Siamese similarity network that includes convolutional layers. Their techniques were applied to ancient Chinese characters. In a similar line, \citet{srivatsan2021neural} used convolutional networks in an unsupervised manner to learn representations (embeddings) of characters in tablets written in Linear B. These embeddings can be used for character classification by comparing their differences, similarly to the previous work.

It is relevant to cite the work of other authors who have worked on problems related to the main task, such as dataset imbalance, low image quality, or illumination conditions. \citet{li2023decoupled} studied the problem of class imbalance in character recognition, where some characters have far fewer samples than others. This creates imbalances in the accuracy of the models trained on them. The authors proposed to perform the training in two phases to address this problem. The characters studied were ancient Chinese characters, and their machine learning model was a Vision Transformer. \citet{agasar2024hybrid} presented a method for enhancing low-resolution Kannada stone inscription images. They considered issues in the images related to perspective distortion, diverse lighting conditions, minimal disparity between the foreground and background, lack of standardised text size and shape, reduced perceptible colour contrast, and associated noises. Similarly, \citet{jayanthi2024comparative} compared a wide range of pre-processing methods to enhance the legibility of ancient Indian script from diverse stone-background structures. In a different line of work, \citet{rest2022illumination} focused on illumination techniques to augment a dataset to improve the classification of cuneiform characters. They used a ResNeXt convolutional neural network for their training. Similarly, but in a different domain, \citet{cucci2024hyperspectral} used hyperspectral imaging with a Mask R-CNN to segment ancient Egyptian hieroglyphs.

\section{Data}\label{data}

Palaeographic analysis has multiple uses and applications. Traditionally, it has commonly been used to infer chronological information. The attestation of particular styles of writing and/or the presence of certain character variants allows us to trace the development and evolution of writing systems. Another major use of palaeographic analysis is related to the spread of alphabets, writing systems and styles as a result of territorial expansion, power and influence. A major aspect of our collection of inscriptions is the variety of types of support (block, pot shard, plaque) and materials (marble, limestone, glazed pottery, plaster, mosaic) with their respective inscribing techniques (chiselled, scratched, painted). The wealth of attested letter forms per alphabet is a result of practical technical considerations, such as surface density and grain size, as much as it represents stages in stylistic development.

\begin{figure}[htp!]
    \centering
    \begin{subfigure}{0.124\textwidth}
        \centering
        \includegraphics[width=\linewidth]{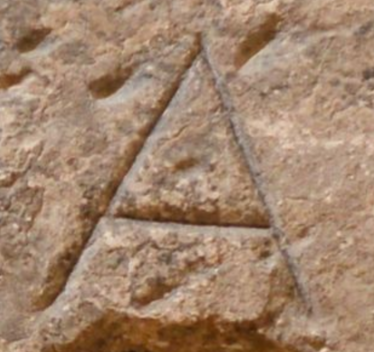}
    \end{subfigure}
    \vspace{0.1cm}
    \begin{subfigure}{0.11\textwidth}
        \centering
        \includegraphics[width=\linewidth]{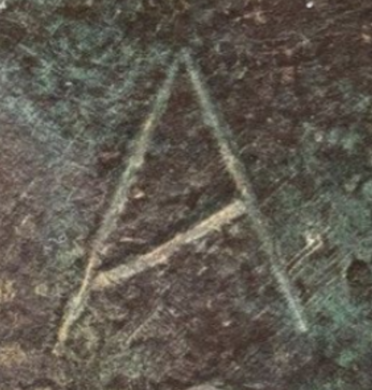}
    \end{subfigure}
    \vspace{0.1cm}
    \begin{subfigure}{0.095\textwidth}
        \centering
        \includegraphics[width=\linewidth]{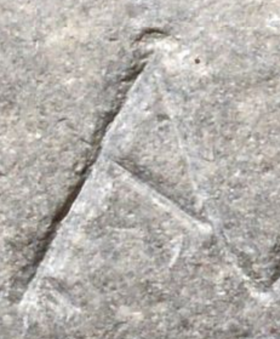}
    \end{subfigure}
    \vspace{0.1cm}
    \begin{subfigure}{0.082\textwidth}
        \centering
        \includegraphics[width=\linewidth]{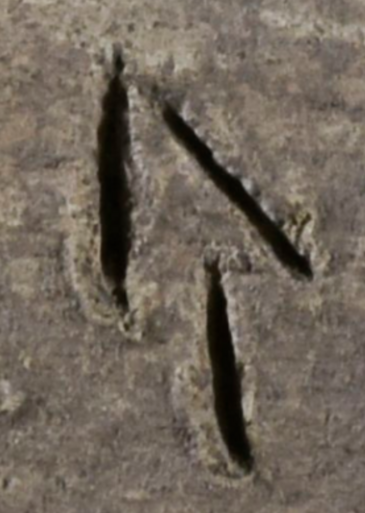}
    \end{subfigure}
    \begin{subfigure}{0.11\textwidth}
        \centering
        \includegraphics[width=\linewidth]{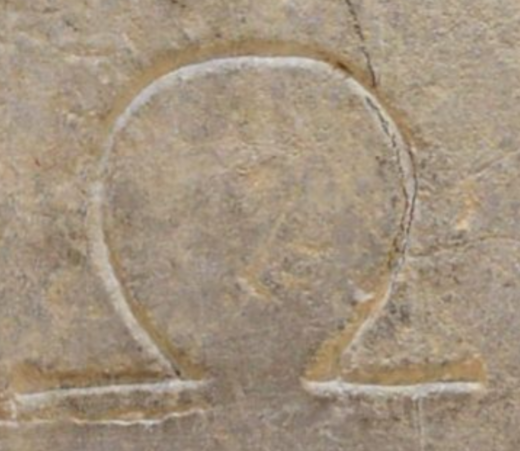}
    \end{subfigure}
    \begin{subfigure}{0.13\textwidth}
        \centering
        \includegraphics[width=\linewidth]{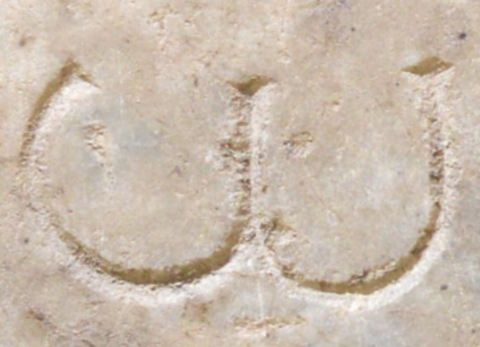}
    \end{subfigure}
    \begin{subfigure}{0.046\textwidth}
        \centering
        \includegraphics[width=\linewidth]{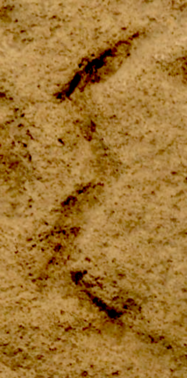}
    \end{subfigure}
    \begin{subfigure}{0.057\textwidth}
        \centering
        \includegraphics[width=\linewidth]{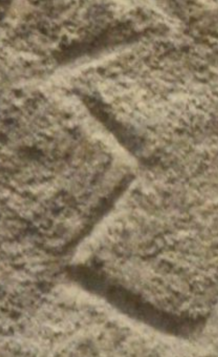}
    \end{subfigure}
    \caption{Examples of letter variants. Top row from left to right: a) alpha with horizontal bar, b) alpha with ascending bar, c) alpha with descending bar, d) alpha with vertical bar. Bottom row from left to right: e) omega variant consisting of a rounded bowl and two feet attached to the bottom on the baseline, f) omega variant of two rounded bowls open at the top resembling a Latin W, g) archaic shape of iota, h) common shape of sigma.}
    \label{fig:letter_examples}
\end{figure}

Hence, palaeographic analysis relies on fine-grained classification of characters, allographs, and variants, defined by differences in features which would vary by letter and would not necessarily correspond to the letter’s complexity of structure. For example, in the Sicilian attestations of the letter omicron, we have five different types: round, oval, rhomboid, square, round with a dot in the middle. Other characters, however, present hierarchical variation, where one type may have multiple subtypes. e.g. alpha with a straight crossbar where the crossbar may be 1) horizontal (Fig. \ref{fig:letter_examples}a), 2) ascending (Fig. \ref{fig:letter_examples}b), 3) descending (Fig. \ref{fig:letter_examples}c), 4) vertical (Fig. \ref{fig:letter_examples}d); further, 2) ascending may itself have sub-variants, e.g. 2.1) ascending from the middle and 2.2) ascending from the baseline. Yet another classification complication is letters which are represented with different characters, like omega with its variant consisting of a rounded bowl and two feet attached to the bottom on the baseline (Fig. \ref{fig:letter_examples}e), and the later variant of two rounded bowls open at the top, resembling a Latin W (Fig. \ref{fig:letter_examples}f). Those two variants, being made of different structural components, are classified as characters, each with its own variants. In our collection of inscriptions, the most complex confusion cases are presented by letters attested throughout their phases of development, from the first written documents in Sicily in the various Archaic Greek alphabets before the standardisation of the Greek alphabet as we know it. A clear example is the archaic shape of iota (Fig. \ref{fig:letter_examples}g), which looks identical to one of the most common shapes of sigma (Fig. \ref{fig:letter_examples}h).

It becomes clear that classification of letter variants in these complex documents presents a number of issues, some related to the lighting conditions in the photographs, but most due to the nature of the materials and the inherent complexity of the history of human writing systems and their development. Different levels of variation and dependence between classes, not to mention the presence of two alphabets in one place, present a real-life challenge to finding the balance between automation, correction, context and human interpretation.

The dataset comes from a corpus of ancient inscriptions from Sicily \citep{noel2026crossreads,prag2026isicily,prag2021isicily}. Our sub-corpus of 300 inscriptions with palaeographic annotations deconstructing the letter forms contains both Ancient Greek and Latin texts. Of those 300, we picked 227 for this computer vision project.

The human-curated dataset consists of image annotations of separate characters in bounding boxes, linked to the text transcription of the inscription. Each annotation is then classified by the palaeographer into a type. The typology of letterforms is composed of definitions for each attested variant of each character\footnote{\url{https://kingsdigitallab.github.io/crossreads/data/allographs/types/all.html}}. These definitions are based on the structure of each character, e.g. the structural components which make this character recognisable as such. For alpha these are: left stroke, right stroke, apex and crossbar. Within these parameters the components may have various features, e.g. the crossbar could be horizontal, ascending, broken, or detached. The combinations of component-feature pairs for each character constitute the definitions of our typology. The definitions follow a structured hierarchy of the components and their attested variations (features), organised in a logical way, e.g. A1: A with straight crossbar → A1.1: A with straight crossbar, ascending → A1.1.1: A with straight crossbar, ascending from the baseline. 

These seemingly minute differences are, however, historically significant and can shift the dating of a document by, on average, a hundred years.

Given the laborious nature of manual annotation and classification, any attempt at scaling up palaeographic research, whether with more Sicilian material or through a comparative study of another area, makes a degree of automation essential. 

The primary dataset consists of 227 images of inscriptions, on which 5,480 annotations have been made. Images of the individual characters have been extracted from this dataset pertaining to each annotation. We use these individual images to train models for one of the two machine learning tasks assessed in this study, that of character classification. We will refer to this set of 5,480 images as the classification dataset. The classes considered in this task are detailed in Section \ref{method_class}.

The second machine learning task applied here is character position detection. In the primary dataset, the images often lack annotations for all the characters visible within them. This would make it difficult to use them for the character position detection task, as the models would be trained to ignore clearly visible characters. Therefore, a subset of images has been selected for this second task. In this case, 137 of the initial 227 images have been selected; these were identified through manual inspection as containing complete, or near complete character annotations. We will refer to this set of 137 images as the position dataset. This same dataset has also been used for the final end-to-end pipeline evaluation.

Both datasets have been randomly split into training, validation and test sets, with an approximate ratio of 80/10/10, and including approximately half of the images/annotations in Greek and the other half in Latin.

The classification dataset contains the following numbers of annotations in the training, validation, and test sets, respectively: 4515, 543, and 422. The position dataset contains the following numbers of images in the training, validation, and test sets, respectively: 110, 14, and 13.

\section{Methodology}\label{methodology}

Many of the machine learning models used in this project can generally be trained to provide, given an image, both the positions and the categories of the characters present in it. However, as we have a separate dataset for each task, as explained in Section \ref{data}, we have trained and evaluated models for each task independently.

To complete the project, we subsequently carried out a complete evaluation combining both types of models sequentially in a single pipeline to provide the positions and classes of all characters present in each image. We present below the methodology for each individual task and the end-to-end pipeline evaluation.

\subsection{Character position detection}\label{method_pos}

In the task of character position detection, we train machine learning models to take an image as input and produce as output a set of bounding boxes, each of which contains a character. Bounding boxes are rectangles defined by four numbers: the position of the box’s top-left corner, defined by its X and Y coordinates, the width of the box (W), and the height of the box (H). Additionally, the models return a confidence score for each box, normalised to 1. This confidence score allows outputs above a certain confidence threshold to be selected.

Some of the machine learning models used are capable of producing a `mask' identifying the specific pixels occupied by the character rather than a bounding box. Since the annotations are produced as boxes, these masks are converted to boxes.

\subsubsection{Task evaluation}

For each image, multiple bounding boxes are defined in the dataset’s ground truth to be compared with the boxes produced by the model. To assess the degree of correspondence, we use several metrics: precision, recall, F1 score, mean IoU, and mAP@50.
Precision measures the fraction of boxes that are correct out of the total number of boxes produced. Recall measures the fraction of the boxes that are correct out of the total number of ground truth boxes. The F1 score represents a balance between the two scores, calculated as the harmonic mean of the two. Mean IoU measures the average value of the Intersection over Union; each box generated by the model is compared with its corresponding ground truth box, and the overlap between the two boxes is divided by the area formed by the union of the two boxes. mAP@50 is a complex metric that evaluates the mean average precision at 50\% IoU.

We implement mAP@50 using the torchmetrics\footnote{\url{https://github.com/Lightning-AI/torchmetrics}} library and IoU using the TorchVision\footnote{\url{https://github.com/pytorch/vision}} library.

To calculate these metrics, we need to assign each box produced to one of the ground truth boxes. This is carried out using the linear\_sum\_assignment function from the SciPy\footnote{\url{https://github.com/scipy/scipy}} library. This function maximises the set of pair assignments by taking into account the IoU between each pair (using a minimum threshold), i.e. it selects the boxes that produce the greatest overlap with the ground truth boxes. By default, the minimum IoU threshold used in this project for evaluation is 0.5, and we only consider bounding boxes with a minimum confidence score of 0.3.

\subsubsection{Machine learning models and training process}\label{method_pos_process}

To carry out this task, we have trained and compared multiple machine learning models with various architectures. The architectures include CNN-based and Transformer-based models (although the latter may also use CNNs as part of their architecture) \citep{wu2020recent,zou2023object, arkin2023survey}. The list of models and the source of the pre-trained weights used are presented in Table \ref{models_char_pos}. The pre-trained models used were obtained from the TorchVision library, the Ultralytics\footnote{\url{https://github.com/ultralytics/ultralytics}} library, or the Hugging Face\footnote{\url{https://huggingface.co/models}} platform. The Ultralytics library offers much more restricted control over the training and evaluation process; therefore, while we report its results, we discourage its use. The models have been pre-trained using the COCO 2017 dataset \citep{lin2014microsoft}.

In general, all the parameters of the models are trained. The only exception happens in the case of the TorchVision models. These models are created with the default value for the trainable\_backbone\_layers parameter, which means that only the last layers of their backbones are trained (3 layers, except for ssd300 vgg16, which is 4).

\begin{table*}[!htp]
    \centering
    \caption{Machine learning models used for the character position detection task.}\label{models_char_pos}
    \renewcommand{\arraystretch}{1.15}
    \begin{tabular}{|p{0.15\textwidth}|p{0.23\textwidth}|p{0.05\textwidth}|p{0.47\textwidth}|}
    \hline
        \textbf{Model} & \textbf{Pre-trained weights} & \textbf{Params.} & \textbf{Description} \\ \hline
        fasterrcnn\_resnet50\allowbreak\_fpn\_v2 & torchvision & 43M & Faster R-CNN model \citep{ren2015faster} with a ResNet-50-FPN backbone \citep{he2016deep} \citep{lin2017feature} and additional improvements \citep{li2021benchmarking} \\ \hline
        fasterrcnn\_mobilenet\allowbreak\_v3\_large\_fpn & torchvision & 19M &  Faster R-CNN model \citep{ren2015faster} with a MobileNetV3-Large FPN backbone \citep{howard2019searching} \citep{lin2017feature} \\ \hline
        retinanet\_resnet50\allowbreak\_fpn\_v2 & torchvision & 38M &  RetinaNet model \citep{zhang2020bridging} with a ResNet-50-FPN backbone \citep{he2016deep} \citep{lin2017feature} \\ \hline
        ssd300\_vgg16 & torchvision & 35M &  SSD300 model \citep{liu2016ssd} with a VGG16 backbone \citep{simonyan2014very} \\ \hline
        maskrcnn\_resnet50\_fpn & torchvision & 44M &  Mask R-CNN model \citep{he2017mask} with a ResNet-50-FPN backbone \citep{he2016deep} \citep{lin2017feature} \\ \hline
        fcos\_resnet50\_fpn & torchvision & 32M & Fully Convolutional One-Stage (FCOS) model \citep{tian2019fcos} with a ResNet-50-FPN backbone \citep{he2016deep} \citep{lin2017feature} \\ \hline
        yolo26x & Ultralytics & 56M &  YOLO model \citep{redmon2016you} \citep{yolo26_ultralytics} \\ \hline
        detr\_resnet50 & facebook/detr-resnet-50 & 42M &  DEtection TRansformer (DETR) model \citep{carion2020end} with ResNet-50 backbone \citep{he2016deep} \\ \hline
        detr\_resnet101\_dc5 & facebook/detr-resnet-101-dc5 & 61M &  DETR model \citep{carion2020end} with ResNet-101 backbone (dilated C5 stage) \citep{he2016deep} \\ \hline
        deformable\_detr & SenseTime/deformable-detr & 40M &  Deformable Detection Transformer (DETR) model \citep{zhudeformable} \\ \hline
        conditional\_detr\allowbreak\_resnet50 & microsoft/conditional-detr-resnet-50 & 44M &  Conditional DETR model \citep{meng2021conditional} with ResNet-50 backbone \citep{he2016deep} \\ \hline
        rtdetr\_x & Ultralytics & 76M &  Real-Time Detection Transformer (RT-DETR) encoder-decoder model \citep{zhao2024detrs} with a ResNet-101 backbone \citep{he2016deep} \\ \hline
        yolos\_base & hustvl/yolos-base & 86M &  YOLOS Vision Transformer (ViT) trained using the DETR loss \citep{fang2021you} \\ \hline
    \end{tabular}
\end{table*}

The training process was carried out in two phases: an initial hyperparameter tuning phase to identify the optimal hyperparameters, followed by a longer final training phase using those hyperparameters. The hyperparameter tuning was carried out over 10 epochs, and the final training was done over 100 epochs.

Once the models were trained, a threshold tuning phase was carried out using the best trained model, evaluating the optimal values for the IoU and confidence score thresholds of the boxes to maximise the resulting metrics.
Hyperparameter tuning was carried out using the Optuna\footnote{\url{https://github.com/optuna/optuna}} library, except for the Ultralytics models, which use their own library and fitness metric. This phase was carried out for each model with 70 trials, maximising the mAP@50 metric. We analysed the following parameters: learning rate (1e-5 to 1e-2, except for focal loss models, where we used 1e-6 to 5e-4), weight decay (1e-6 to 1e-3), max grad norm (1.0 and 0.1 for focal loss models), and momentum (0.7 to 0.99).

Training was carried out using the PyTorch\footnote{\url{https://github.com/pytorch/pytorch}} library. We used gradient clipping, AdamW as the optimiser for models from the DETR and Ultralytics families, and SGD for the others. We used a batch size of 2.

The models in the DETR family have been implemented in slightly different ways. The Conditional/Deformable/RT-DETR models use focal loss, and the class head outputs num\_labels logits trained with a sigmoid function (there is no dedicated “no-object” category). Standard DETR models are trained using cross-entropy with softmax, and the class head outputs num\_labels+1 logits (i.e. including a “no-object” logit). In both models, images are rescaled so that the maximum dimension does not exceed 1333 pixels to avoid memory issues. The images were normalised using the ImageNet mean and standard deviation, padded to the same height/width in each batch rounded to a multiple of 32, and a pixel mask was included so that the attention mechanism of the models ignores the padding. During training, non-maximum suppression (NMS) with an IoU threshold of 0.5 was applied to remove duplicate detections from multiple queries converging on the same object.

\subsection{Character classification}\label{method_class}

The machine learning models trained for the character classification task take a single image of a character as input and return the class to which that character belongs as output. The characters are annotated in extensive detail, identifying multiple levels of features within each one. The models have been trained independently at different levels of complexity to assess their ability to detect these features. Specifically, we have considered four levels of classes:
\begin{itemize}
    \item ``\textbf{Character}''. 46 classes. This class identifies the script and the character, regardless of their features.
    \item ``\textbf{Character\_TypeA}''. 57 classes. This class identifies the script and the character, and the first component of their features. That is, characters type1, type1.3, and type1.3.4 are considered to belong to the same class.
    \item ``\textbf{Character\_TypeB}''. 76 classes. This class identifies the script and the character, and the first and second components of their features. That is to say, for example, it distinguishes between type1.1 and type1.2 characters, but does not distinguish between type1.3.1 and type1.3.4 characters.
    \item ``\textbf{Character\_TypeC}''. 84 classes. This class identifies the script and the character, and the three annotated components of their features. For example, this class is capable of distinguishing between type1.3.2 and type1.3.4 characters.
\end{itemize}

\subsubsection{Task evaluation}

This task is evaluated by comparing the class identified by the machine learning model with the class annotated in the dataset. Positive and negative results can be combined into different metrics, depending on the objective of the task. In the results, we will present the metrics of accuracy, precision, recall and F1 score. The results will be ranked according to the F1 score, which represents a balance between the values of precision and recall. The metrics are implemented using the torchmetrics library.

\subsubsection{Machine learning models and training process}

Similarly to the previous task, we have trained multiple machine learning model architectures. The outputs of this task differ from those of the previous one, so the architectures are different from those used previously. However, some of their sub-components are common to both tasks. Table \ref{models_char_class} shows the models we have used. All the models include an additional linear layer to connect their outputs to the number of classes used in each training.

All the parameters of the models are trained.

The pre-trained models used were obtained from the TorchVision library, the Ultralytics library, the timm PyTorch Image Models library\footnote{\url{https://github.com/huggingface/pytorch-image-models}}\citep{rw2019timm}, or the Hugging Face platform. The base weights of the models have been pre-trained on the ImageNet-1k dataset \citep{imagenet15russakovsky}, except the TrOCR model \citep{li2023trocr}, which was pre-trained on the IAM dataset \citep{marti2002iam}. 

\begin{table*}[!t]
    \centering
    \caption{Machine learning models used for the character classification task.}\label{models_char_class}
    \renewcommand{\arraystretch}{1.15}
    \begin{tabular}{|p{0.15\textwidth}|p{0.23\textwidth}|p{0.05\textwidth}|p{0.47\textwidth}|}
    \hline
        \textbf{Model} & \textbf{Pre-trained weights} & \textbf{Params.} & \textbf{Description} \\ \hline
        resnet101 & torchvision & 44M & ResNet-101 model \citep{he2016deep} \\ \hline
        efficientnet\_v2\_l & torchvision & 118M & EfficientNetV2-L model \citep{tan2021efficientnetv2} \\ \hline
        convnext\_large & torchvision & 197M & ConvNeXt Large model \citep{liu2022convnet} \\ \hline
        vit\_l\_16 & torchvision & 304M & Vision Transformer (ViT) large \citep{dosovitskiy2020image} model  \\ \hline
        vgg16 & torchvision & 138M & VGG16 model \citep{simonyan2014very} \\ \hline
        mobilenet\_v3\_large & torchvision & 5M & MobileNetV3-Large model \citep{howard2019searching} \\ \hline
        swin\_v2\_b & torchvision & 87M & Swin Transformer V2 model \citep{liu2022swin} \\ \hline
        maxvit\_t & torchvision & 31M & MaxViT vision transformer model \citep{tu2022maxvit} \\ \hline
        resnet50 & torchvision & 25M & ResNet-50 model \citep{he2016deep} \\ \hline
        yolo26x-cls & Ultralytics & 30M &  YOLO model \citep{redmon2016you} \citep{yolo26_ultralytics} \\ \hline
        vit\_hf & timm/vit\_base\_patch16\allowbreak\_224 & 86M & ViT base model \citep{dosovitskiy2020image} ViT-B/16  \\ \hline
        dinov2\_hf & timm/vit\_base\_patch14\allowbreak\_dinov2 & 86M & ViT base model  \citep{dosovitskiy2020image} ViT-B/14 using the DINOv2 method \citep{oquab2023dinov2} \\ \hline
        eva02\_base & timm/eva02\_base\allowbreak\_patch14\_224.mim\_in22k & 86M & EVA-02 \citep{fang2024eva} ViT model pre-trained with masked image modelling and CLIP features alignment \\ \hline
        trocr\_hf & microsoft/trocr-large-handwritten & 558M & Transformer-based OCR model TrOCR \citep{li2023trocr} \\ \hline
    \end{tabular}
\end{table*}

The training process was split into a hyperparameter tuning phase and a final training phase, as we did in the previous task. The hyperparameter tuning was carried out over 10 epochs, and the final training was performed over 100 epochs.

Hyperparameter tuning was carried out using the Optuna library, except for the Ultralytics models. This phase was carried out for each model with 30 trials, maximising the F1 score. We analysed the following parameters: learning rate (1e-5 to 3e-3), weight decay (1e-6 to 1e-2), max grad norm (0.5 to 5.0), cross-entropy label smoothing (0, 0.05, 0.1), and momentum for the SGD optimiser (0.85 to 0.95).

Training was carried out using the PyTorch library. We used gradient clipping, AdamW and SGD optimisers, and a batch size of 64. The models use a default image size of 224 pixels, except convnextnext\_large and trocr\_hf, which use 384 pixels. The images were normalised using the ImageNet mean and standard deviation, except for the TrOCR model, which uses its own normalisation. The loss function is cross-entropy.

\subsection{End-to-end training and pipeline}\label{endtoend}

Once we had trained models for each of the individual tasks, we proceeded to evaluate the sequential use of these models. To do this, we developed a pipeline in which a character position detection model takes an image as input and returns the positions of the detected characters, then a character classification model classifies the cropped images from each bounding box to return the class of each character.

This pipeline represents the implementation sought in this project, and also provides us with a more realistic evaluation of the complete task, as the errors from both types of models are combined, thereby resulting in lower values for the metrics.

In this evaluation, we selected the top 5 performing models from the previous tasks and evaluated all possible combinations of these models.

In addition to this pipeline, we have trained single-stage end-to-end models to compare them with our two-stage approach. As in previous cases, we carried out a hyperparameter tuning phase followed by a final training phase. The hyperparameter tuning phase consisted of 25 trials of 30 epochs each, and the final training phase consisted of 100 epochs. The remaining details of the training process are the same as those presented in Section \ref{method_pos_process}, with the difference that in that section we only trained the models to detect position, whereas in this case we use both the position and the category of the characters.

\section{Results}\label{results}

In the following, we present the results of the character position detection and character classification tasks separately, followed by an evaluation of the combination of the models trained for the two tasks.

\subsection{Character position detection}\label{results_pos}

The results of the character position detection task are presented in Table \ref{tab:eval_char_pos}.


\begin{table*}[!t]
    \centering
    \caption{Evaluation results for the character position detection task.}\label{tab:eval_char_pos}
    \begin{tabular}{|l|l|l|l|l|l|l|}
    \hline
        \textbf{Model} & \textbf{Epoch} & \textbf{Mean IoU} & \textbf{Recall} & \textbf{Prec} & \textbf{F1} & \textbf{mAP@50} \\ \hline
        detr\_resnet101\_dc5 & 90 & 0.755 & 0.762 & 0.710 & \textbf{0.735} & 0.666 \\ \hline
        yolo26x & 16 & \textbf{0.805} & 0.750 & 0.709 & 0.729 & \textbf{0.738} \\ \hline
        fasterrcnn\_resnet50\_fpn\_v2 & 32 & 0.801 & 0.750 & 0.707 & 0.728 & 0.684 \\ \hline
        deformable\_detr & 78 & 0.799 & 0.668 & 0.772 & 0.716 & 0.590 \\ \hline
        conditional\_detr\_resnet50 & 44 & 0.781 & 0.639 & 0.788 & 0.706 & 0.576 \\ \hline
        retinanet\_resnet50\_fpn\_v2 & 49 & 0.772 & 0.754 & 0.639 & 0.692 & 0.703 \\ \hline
        detr\_resnet50 & 67 & 0.737 & 0.770 & 0.553 & 0.644 & 0.672 \\ \hline
        fasterrcnn\_mobilenet\_v3\_large\_fpn & 12 & 0.733 & 0.676 & 0.593 & 0.632 & 0.587 \\ \hline
        maskrcnn\_resnet50\_fpn & 7 & 0.773 & 0.811 & 0.517 & 0.632 & 0.705 \\ \hline
        yolos\_base & 60 & 0.713 & 0.598 & 0.500 & 0.545 & 0.460 \\ \hline
        ssd300\_vgg16 & 29 & 0.698 & 0.434 & 0.642 & 0.518 & 0.436 \\ \hline
        rtdetr\_x & 95 & 0.776 & 0.742 & 0.313 & 0.440 & 0.506 \\ \hline
        fcos\_resnet50\_fpn & 9 & 0.779 & 0.865 & 0.285 & 0.428 & 0.725 \\ \hline
    \end{tabular}
\end{table*}

In terms of mAP@50, the best results are obtained by the yolo26x model (0.74), followed by fcos\_resnet50\_fpn (0.73), and maskrcnn\_resnet50\_fpn (0.71). The top DETR model of the list is detr\_resnet50 (0.67).

Regarding the F1 score, the top metrics are reached by detr\_resnet101\_dc5 (0.74), yolo26x/fasterrcnn\_resnet50\_fpn\_v2 (0.73), and deformable\_detr (0.72).

The highest mean IoU values are achieved by yolo26x (0.80), and fasterrcnn\_resnet50\_fpn\_v2/deformable\_detr (0.80).

It is worth noting that while CNN-based models such as fasterrcnn\_resnet50\_fpn\_v2 or fcos\_resnet50\_fpn can achieve top metrics in around 10 epochs, DETR-based models need between 50 and 100 epochs.

\begin{figure}[htp!]
    \centering
    \begin{subfigure}{0.50\textwidth}
        \centering
        \includegraphics[width=\linewidth]{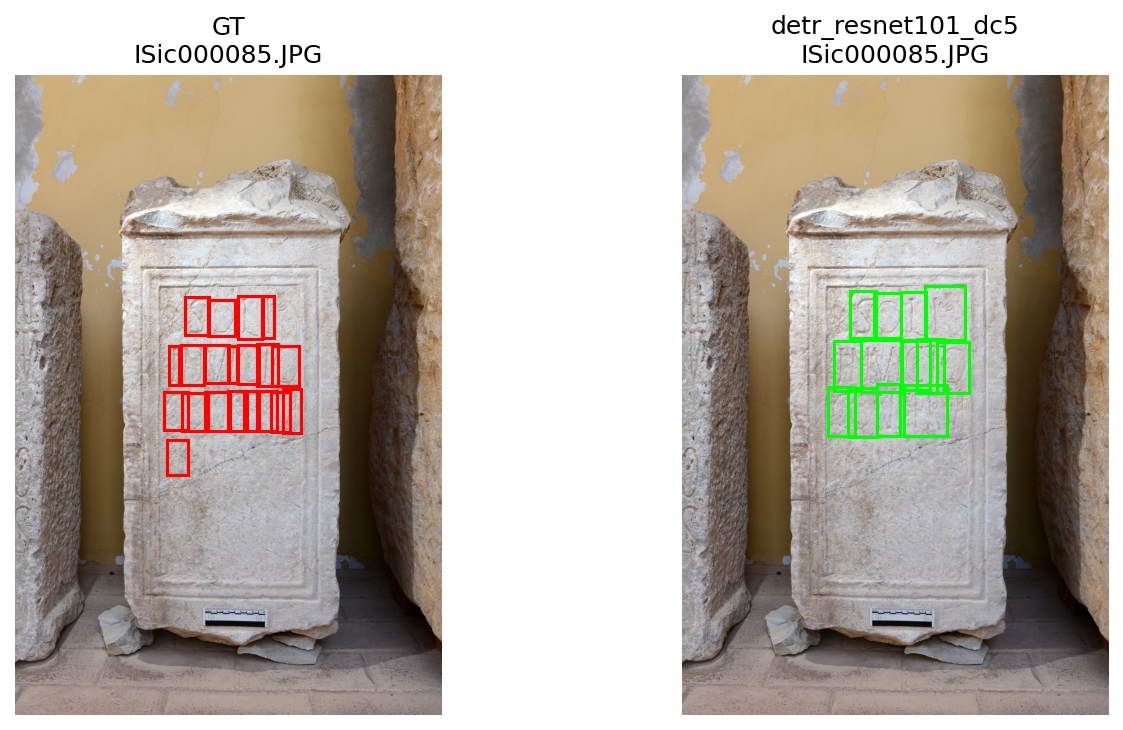}
    \end{subfigure}
    \vspace{0.1cm}
    \begin{subfigure}{0.50\textwidth}
        \centering
        \includegraphics[width=\linewidth]{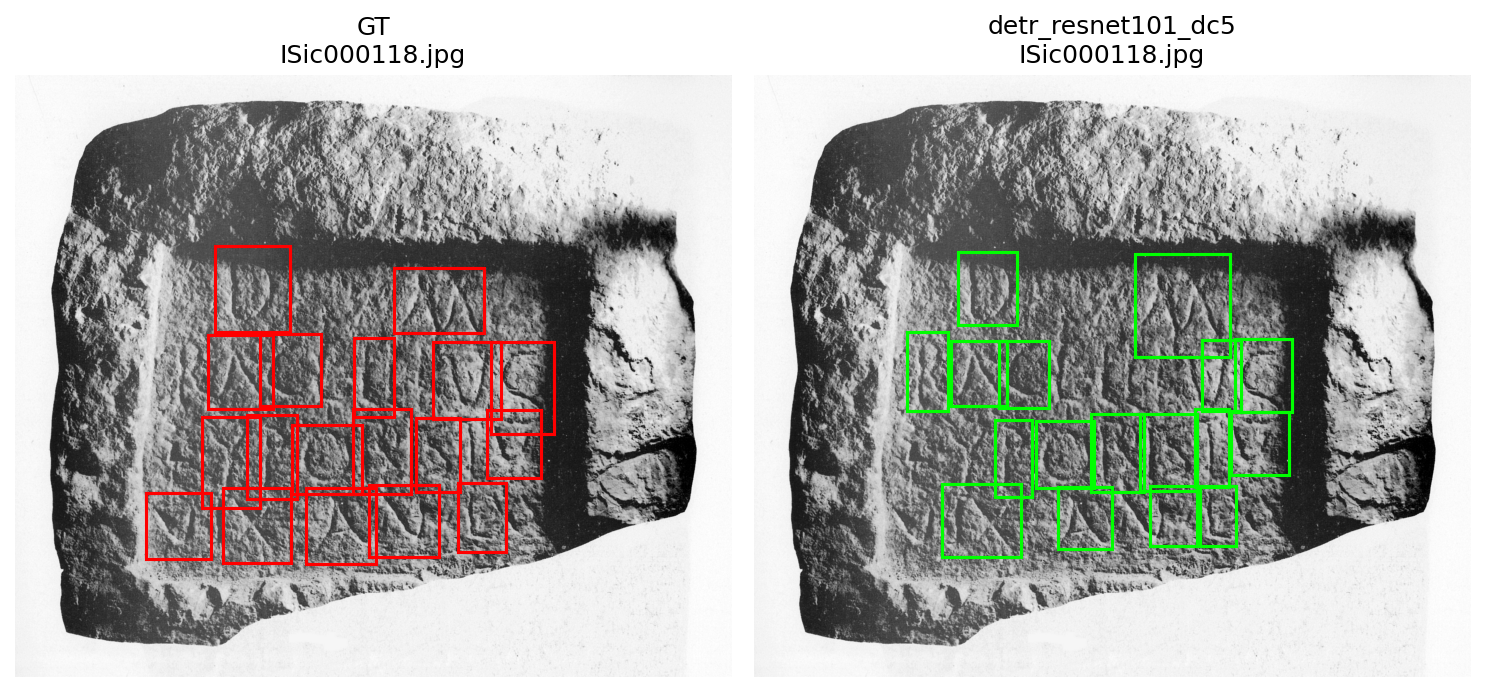}
    \end{subfigure}
    \vspace{0.1cm}
    \begin{subfigure}{0.50\textwidth}
        \centering
        \includegraphics[width=\linewidth]{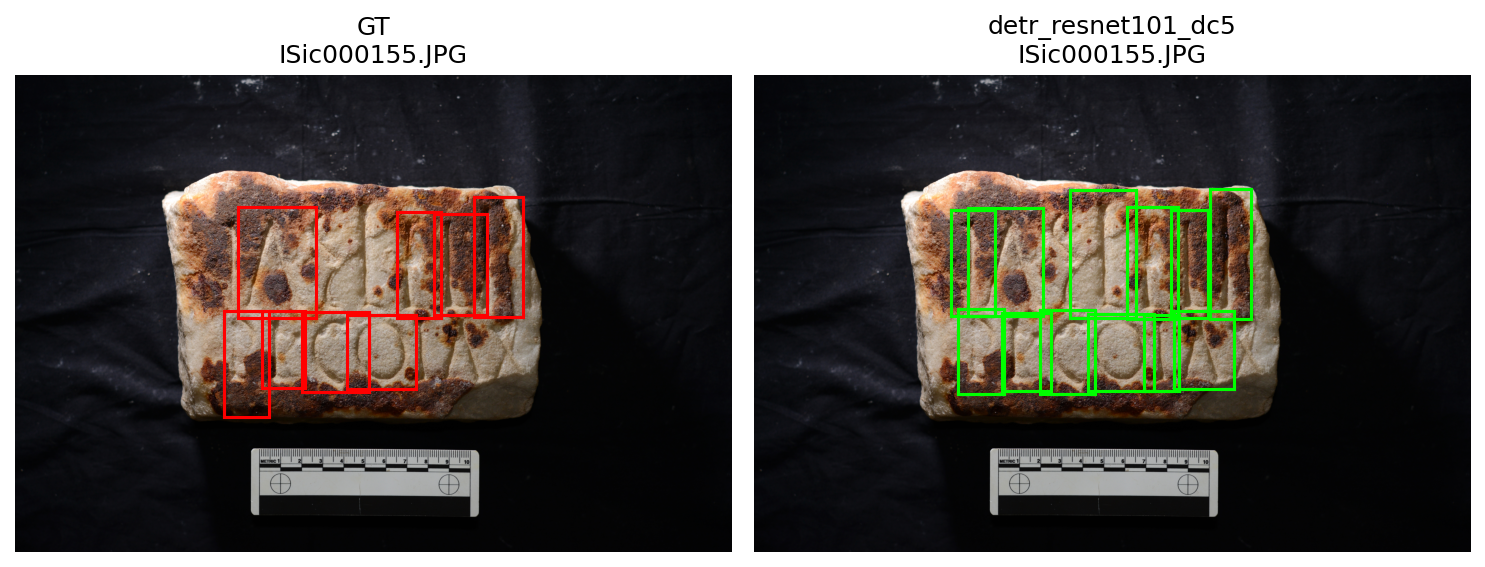}
    \end{subfigure}
    \vspace{0.1cm}
    \begin{subfigure}{0.50\textwidth}
        \centering
        \includegraphics[width=\linewidth]{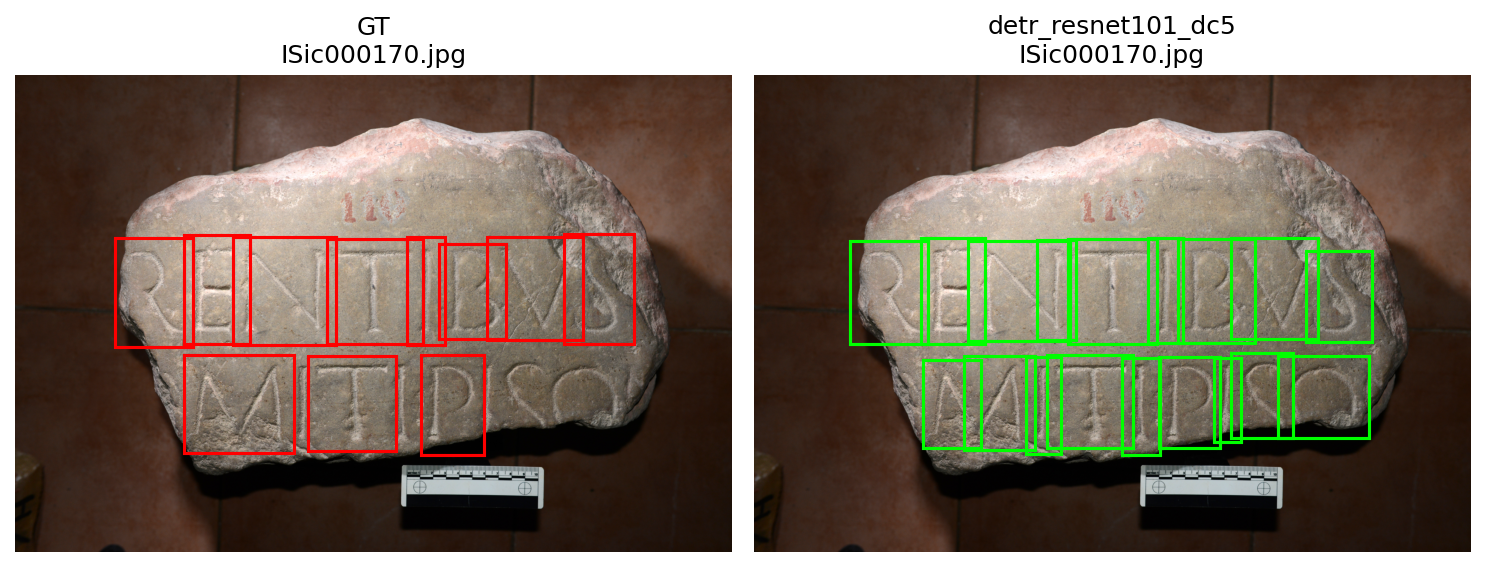}
    \end{subfigure}
    \caption{Character position detection task outputs using the model  detr\_resnet101\_dc5. Left: ground truth, right: model outputs. First batch of validation set.}
    \label{fig:outputs_char_pos1}
\end{figure}

In Figure \ref{fig:outputs_char_pos1}, the characters detected by detr\_resnet101\_dc5 are shown compared to the ground truth annotations in some of the validation set images. Additional figures can be found in Appendix \ref{append_fig}.

\subsection{Character classification}\label{results_class}

The results of the character classification task are presented in Tables \ref{tab:eval_char_class_char} to \ref{tab:eval_char_class_chartypec}.

\begin{table}[!ht]
    \centering
    \caption{Evaluation results for the character classification task. ``Character'' classes. 46 classes}\label{tab:eval_char_class_char}
    \footnotesize
    \setlength{\tabcolsep}{3pt}
    \renewcommand{\arraystretch}{1.1}
    \begin{tabular}{|l|c|c|c|c|c|}
    \hline
        \textbf{Model} & \textbf{Epoch} & \textbf{Accuracy} & \textbf{F1} & \textbf{Precision} & \textbf{Recall} \\ \hline
        trocr\_hf & 25 & 0.807 & \textbf{0.756} & 0.782 & 0.749 \\ \hline
        convnext\_large & 12 & 0.804 & 0.753 & 0.782 & 0.757 \\ \hline
        resnet101 & 39 & 0.800 & 0.751 & 0.809 & 0.732 \\ \hline
        dinov2\_hf & 23 & \textbf{0.822} & 0.740 & 0.763 & 0.741 \\ \hline
        maxvit\_t & 26 & 0.806 & 0.739 & 0.764 & 0.740 \\ \hline
        eva02\_base & 14 & 0.817 & 0.733 & 0.748 & 0.742 \\ \hline
        efficientnet\_v2\_l & 32 & 0.820 & 0.725 & 0.755 & 0.721 \\ \hline
        vit\_hf & 20 & 0.772 & 0.690 & 0.731 & 0.685 \\ \hline
        mobilenet\_v3\_large & 13 & 0.776 & 0.683 & 0.747 & 0.664 \\ \hline
        resnet50 & 29 & 0.769 & 0.680 & 0.710 & 0.690 \\ \hline
        vit\_l\_16 & 21 & 0.754 & 0.652 & 0.707 & 0.633 \\ \hline
        vgg16 & 14 & 0.776 & 0.650 & 0.693 & 0.645 \\ \hline
        yolo26x-cls & 47 & 0.522 & 0.470 & 0.590 & 0.444 \\ \hline
        swin\_v2\_b & 7 & 0.337 & 0.219 & 0.324 & 0.217 \\ \hline
    \end{tabular}
\end{table}

\begin{table}[!ht]
    \centering
        \caption{Evaluation results for the character classification task. ``Character\_TypeA'' classes. 57 classes}\label{tab:eval_char_class_chartypea}
    \footnotesize
    \setlength{\tabcolsep}{3pt}
    \renewcommand{\arraystretch}{1.1}
    \begin{tabular}{|l|c|c|c|c|c|}
    \hline
        \textbf{Model} & \textbf{Epoch} & \textbf{Accuracy} & \textbf{F1} & \textbf{Precision} & \textbf{Recall} \\ \hline
        dinov2\_hf & 26 & \textbf{0.778} & \textbf{0.629} & 0.651 & 0.636 \\ \hline
        trocr\_hf & 13 & 0.743 & 0.602 & 0.624 & 0.634 \\ \hline
        efficientnet\_v2\_l & 24 & 0.768 & 0.584 & 0.609 & 0.601 \\ \hline
        maxvit\_t & 39 & 0.743 & 0.584 & 0.589 & 0.604 \\ \hline
        resnet101 & 22 & 0.756 & 0.575 & 0.600 & 0.571 \\ \hline
        convnext\_large & 13 & 0.761 & 0.573 & 0.605 & 0.572 \\ \hline
        eva02\_base & 11 & 0.731 & 0.569 & 0.620 & 0.587 \\ \hline
        mobilenet\_v3\_large & 10 & 0.719 & 0.542 & 0.564 & 0.553 \\ \hline
        resnet50 & 41 & 0.728 & 0.526 & 0.574 & 0.520 \\ \hline
        vit\_hf & 31 & 0.751 & 0.523 & 0.537 & 0.525 \\ \hline
        vit\_l\_16 & 34 & 0.691 & 0.504 & 0.551 & 0.510 \\ \hline
        vgg16 & 29 & 0.677 & 0.502 & 0.547 & 0.510 \\ \hline
        yolo26x-cls & 52 & 0.486 & 0.351 & 0.424 & 0.332 \\ \hline
        swin\_v2\_b & 29 & 0.393 & 0.263 & 0.311 & 0.279 \\ \hline
    \end{tabular}
\end{table}

\begin{table}[!ht]
    \centering
            \caption{Evaluation results for the character classification task. ``Character\_TypeB''. 76 classes}\label{tab:eval_char_class_chartypeb}
    \footnotesize
    \setlength{\tabcolsep}{3pt}
    \renewcommand{\arraystretch}{1.1}
    \begin{tabular}{|l|c|c|c|c|c|}
    \hline
        \textbf{Model} & \textbf{Epoch} & \textbf{Accuracy} & \textbf{F1} & \textbf{Precision} & \textbf{Recall} \\ \hline
        dinov2\_hf & 30 & 0.704 & \textbf{0.532} & 0.558 & 0.548 \\ \hline
        convnext\_large & 9 & \textbf{0.706} & 0.525 & 0.545 & 0.543 \\ \hline
        trocr\_hf & 34 & \textbf{0.706} & 0.525 & 0.541 & 0.546 \\ \hline
        maxvit\_t & 30 & 0.701 & 0.504 & 0.539 & 0.523 \\ \hline
        efficientnet\_v2\_l & 47 & 0.688 & 0.503 & 0.521 & 0.515 \\ \hline
        vit\_hf & 12 & 0.673 & 0.499 & 0.520 & 0.511 \\ \hline
        eva02\_base & 39 & 0.678 & 0.488 & 0.519 & 0.503 \\ \hline
        mobilenet\_v3\_large & 42 & 0.693 & 0.487 & 0.484 & 0.521 \\ \hline
        resnet50 & 16 & 0.660 & 0.469 & 0.491 & 0.485 \\ \hline
        resnet101 & 28 & 0.631 & 0.466 & 0.512 & 0.491 \\ \hline
        vit\_l\_16 & 27 & 0.686 & 0.454 & 0.481 & 0.475 \\ \hline
        vgg16 & 18 & 0.611 & 0.442 & 0.477 & 0.455 \\ \hline
        yolo26x-cls & 68 & 0.428 & 0.276 & 0.322 & 0.285 \\ \hline
        swin\_v2\_b & 20 & 0.379 & 0.240 & 0.263 & 0.254 \\ \hline
    \end{tabular}
\end{table}

\begin{table}[!ht]
    \centering
                \caption{Evaluation results for the character classification task. ``Character\_TypeC'' classes. 84 classes}\label{tab:eval_char_class_chartypec}
    \footnotesize
    \setlength{\tabcolsep}{3pt}
    \renewcommand{\arraystretch}{1.1}
    \begin{tabular}{|l|c|c|c|c|c|}
    \hline
        \textbf{Model} & \textbf{Epoch} & \textbf{Accuracy} & \textbf{F1} & \textbf{Precision} & \textbf{Recall} \\ \hline
        efficientnet\_v2\_l & 9 & 0.688 & \textbf{0.519} & 0.527 & 0.544 \\ \hline
        convnext\_large & 7 & 0.688 & 0.515 & 0.549 & 0.548 \\ \hline
        dinov2\_hf & 26 & \textbf{0.717} & 0.511 & 0.526 & 0.529 \\ \hline
        eva02\_base & 30 & 0.650 & 0.507 & 0.530 & 0.541 \\ \hline
        trocr\_hf & 13 & 0.668 & 0.503 & 0.526 & 0.542 \\ \hline
        resnet101 & 23 & 0.678 & 0.502 & 0.539 & 0.512 \\ \hline
        resnet50 & 22 & 0.673 & 0.502 & 0.554 & 0.511 \\ \hline
        vit\_hf & 20 & 0.678 & 0.492 & 0.508 & 0.517 \\ \hline
        vgg16 & 15 & 0.647 & 0.491 & 0.514 & 0.502 \\ \hline
        mobilenet\_v3\_large & 41 & 0.678 & 0.476 & 0.489 & 0.501 \\ \hline
        maxvit\_t & 10 & 0.621 & 0.465 & 0.478 & 0.506 \\ \hline
        vit\_l\_16 & 4 & 0.611 & 0.439 & 0.465 & 0.465 \\ \hline
        yolo26x-cls & 27 & 0.335 & 0.225 & 0.284 & 0.219 \\ \hline
        swin\_v2\_b & 8 & 0.284 & 0.165 & 0.227 & 0.181 \\ \hline
    \end{tabular}
\end{table}

Across the four classification experiments, the top two positions are dominated by the models trocr\_hf, dinov2\_hf, efficientnet\_v2\_l, and convnext\_large.

The metrics decrease as we increase the number of classes. F1 goes from 0.756 to 0.519, and the accuracy goes from 0.822 to 0.717.

In this task, the models are able to reach top results between 10 and 30 epochs, independently of the architecture.

If we take computational constraints into account, the trained models dinov2\_hf and efficientnet\_v2\_l can be run on lighter hardware, since they take only 2.4Gb of VRAM, while convnext\_large uses 10.4Gb and trocr\_hf uses 7.3Gb.

In Appendix \ref{append_conf} can be found the confusion matrices for the dinov2\_hf model, for the four experiments.

\subsection{End-to-end pipeline}\label{results_endtoend}

As explained in Section \ref{endtoend}, for each of the four character categories, we evaluated 25 models, combining the top 5 performing models from each individual task. From these results, we selected the 5 combinations that produced the best results for each character category, limiting ourselves to one combination per position detection model. These results can be seen in Table \ref{tab:eval_endtoend}.

\begin{table*}[!t]
    \centering
     \caption{Selected evaluation results for the end-to-end pipeline.}\label{tab:eval_endtoend}
    \renewcommand{\arraystretch}{1.15}
    \begin{tabular}{|p{0.11\linewidth}|p{0.25\linewidth}|p{0.07\linewidth}|p{0.08\linewidth}|p{0.07\linewidth}|p{0.07\linewidth}|p{0.07\linewidth}|p{0.07\linewidth}|}
    \hline
        \textbf{Feature\allowbreak Detection} & \textbf{Model} & \textbf{Mean IoU} & \textbf{Det. Recall} & \textbf{Det. Prec} & \textbf{Class Acc.} & \textbf{Det. F1} & \textbf{mAP\allowbreak@50} \\ \hline
        Character & fasterrcnn\_resnet50\allowbreak\_fpn\_v2+maxvit\_t & 0.805 & 0.754 & 0.687 & 0.865 & \textbf{0.719} & 0.600 \\ \hline
        Character & detr\_resnet101\_dc5\allowbreak+maxvit\_t & 0.760 & 0.759 & 0.683 & 0.799 & \textbf{0.719} & 0.547 \\ \hline
        Character & deformable\_detr\allowbreak+convnext\_large & 0.800 & 0.674 & 0.754 & 0.881 & 0.711 & 0.544 \\ \hline
        Character & conditional\_detr\allowbreak\_resnet50+convnext\_large & 0.784 & 0.644 & 0.768 & 0.888 & 0.701 & 0.564 \\ \hline
        Character & retinanet\_resnet50\allowbreak\_fpn\_v2+convnext\_large & 0.777 & 0.759 & 0.622 & 0.855 & 0.683 & \textbf{0.624} \\ \hline
        \hline
        Character\_TypeA & deformable\_detr\allowbreak+dinov2\_hf & 0.801 & 0.680 & 0.716 & 0.550 & \textbf{0.698} & 0.350 \\ \hline
        Character\_TypeA & fasterrcnn\_resnet50\allowbreak\_fpn\_v2+maxvit\_t & 0.805 & 0.752 & 0.645 & 0.593 & 0.694 & 0.402 \\ \hline
        Character\_TypeA & detr\_resnet101\_dc5\allowbreak+efficientnet\_v2\_l & 0.768 & 0.748 & 0.634 & 0.506 & 0.686 & 0.361 \\ \hline
        Character\_TypeA & conditional\_detr\allowbreak\_resnet50+efficientnet\_v2\_l & 0.786 & 0.640 & 0.717 & 0.549 & 0.676 & 0.371 \\ \hline
        Character\_TypeA & retinanet\_resnet50\allowbreak\_fpn\_v2+trocr\_hf & 0.779 & 0.761 & 0.587 & 0.509 & 0.663 & \textbf{0.404} \\ \hline
        \hline
        Character\_TypeB & deformable\_detr\allowbreak+efficientnet\_v2\_l & 0.804 & 0.687 & 0.645 & 0.522 & \textbf{0.665} & 0.300 \\ \hline
        Character\_TypeB & fasterrcnn\_resnet50\allowbreak\_fpn\_v2+efficientnet\_v2\_l & 0.808 & 0.763 & 0.583 & 0.556 & 0.661 & 0.363 \\ \hline
        Character\_TypeB & conditional\_detr\allowbreak\_resnet50+convnext\_large & 0.787 & 0.652 & 0.652 & 0.488 & 0.652 & 0.326 \\ \hline
        Character\_TypeB & detr\_resnet101\_dc5\allowbreak+convnext\_large & 0.771 & 0.748 & 0.565 & 0.500 & 0.644 & 0.339 \\ \hline
        Character\_TypeB & retinanet\_resnet50\allowbreak\_fpn\_v2+convnext\_large & 0.780 & 0.763 & 0.524 & 0.517 & 0.621 & \textbf{0.421} \\ \hline
        \hline
        Character\_TypeC & deformable\_detr\allowbreak+efficientnet\_v2\_l & 0.802 & 0.681 & 0.607 & 0.484 & \textbf{0.642} & 0.261 \\ \hline
        Character\_TypeC & fasterrcnn\_resnet50\allowbreak\_fpn\_v2+maxvit\_t & 0.805 & 0.755 & 0.548 & 0.500 & 0.635 & 0.295 \\ \hline
        Character\_TypeC & conditional\_detr\allowbreak\_resnet50+maxvit\_t & 0.785 & 0.644 & 0.611 & 0.438 & 0.627 & 0.304 \\ \hline
        Character\_TypeC & detr\_resnet101\_dc5\allowbreak+maxvit\_t & 0.767 & 0.739 & 0.531 & 0.425 & 0.618 & 0.282 \\ \hline
        Character\_TypeC & retinanet\_resnet50\allowbreak\_fpn\_v2+dinov2\_hf & 0.777 & 0.755 & 0.493 & 0.444 & 0.597 & \textbf{0.322} \\ \hline
    \end{tabular}
\end{table*}

From the results, it can be observed that increasing the complexity of the detected features reduces the values of the metrics. The top classification accuracy drops from 0.88 to 0.50 as we move from “Character” to “Character\_TypeC” features, and the mAP@50 value falls from 0.62 to 0.32.

If our objective is to obtain the highest possible F1 and mAP@50 values, our recommendation in this case is the fasterrcnn\_resnet50\_fpn\_v2 and conditional\_detr\_resnet50 models for the detection phase of the pipeline.
 
If we examine the full results, the choice of model for the second phase, among those evaluated here, does not produce significant variations in the final results. However, given the numerical results, maxvit\_t and convnext\_large appear to consistently rank among the top performers.

As discussed in Section 4, we have also trained several single-stage end-to-end models to compare with the results from the pipeline. Specifically, we used the five models employed here in the first stage of the pipeline and trained them to detect only the “Character” features. In terms of F1 score, the values when switching from double-stage to single-stage decrease by between 8\% and 40\% (in the cases of fasterrcnn\_resnet50\_fpn\_v2 and deformable\_detr respectively). In relation to the mAP@50 value, they decrease by between 5\% and 66\% (again for the same models). The CNN-based models show a smaller difference, but nonetheless significant; the retinanet\_resnet50\_fpn\_v2 model shows a 20\% reduction in the F1 score and a 24\% reduction in the mAP@50. The advantage of the double-stage architecture is therefore conclusive.

\section{Conclusions}\label{conclusions}

In this project, we have carried out a comprehensive evaluation of machine learning models for the localisation and classification of characters in ancient stone inscriptions. We have used a challenging, realistic dataset with a wide range of image conditions and quality. The inherent complexity of inscribed objects in terms of alphabet development and the variety of attested letterforms presented us with additional classification issues.

In our evaluation, we compared 13 models for the character position detection task and 14 models for the character classification task. In both cases, the models included convolutional and transformer-based neural networks. Additionally, we compared the results with end-to-end trained models designed to perform both character localisation and classification in a single stage.

For the character position detection task, we obtained values of 0.74 for mAP@50, 0.73 for the F1 score, and 0.80 for mean IoU. In the character classification task, we obtained a range of maximum values from 0.76 to 0.52 for the F1 score, and from 0.82 to 0.71 for accuracy, as we increased the number of classes to be considered.

In the evaluation of the complete pipeline for both tasks, we obtained a range of values from 0.72 to 0.64 for the detection F1 score and from 0.62 to 0.32 for mAP@50, again as we varied the number of classes to be considered.

\appendices

\section{Additional figures}\label{append_fig}

\begin{figure}[htp!]
    \centering
    \begin{subfigure}{0.50\textwidth}
        \centering
        \includegraphics[width=\linewidth]{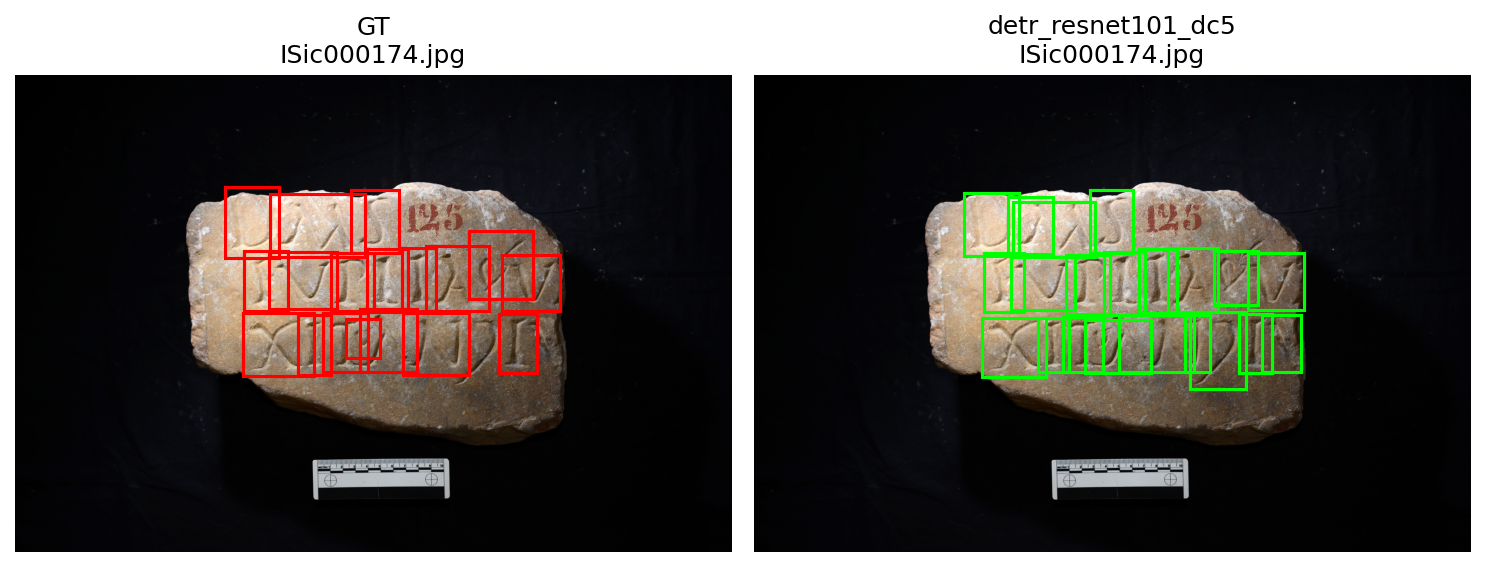}
    \end{subfigure}
    \vspace{0.3cm}
    \begin{subfigure}{0.50\textwidth}
        \centering
        \includegraphics[width=\linewidth]{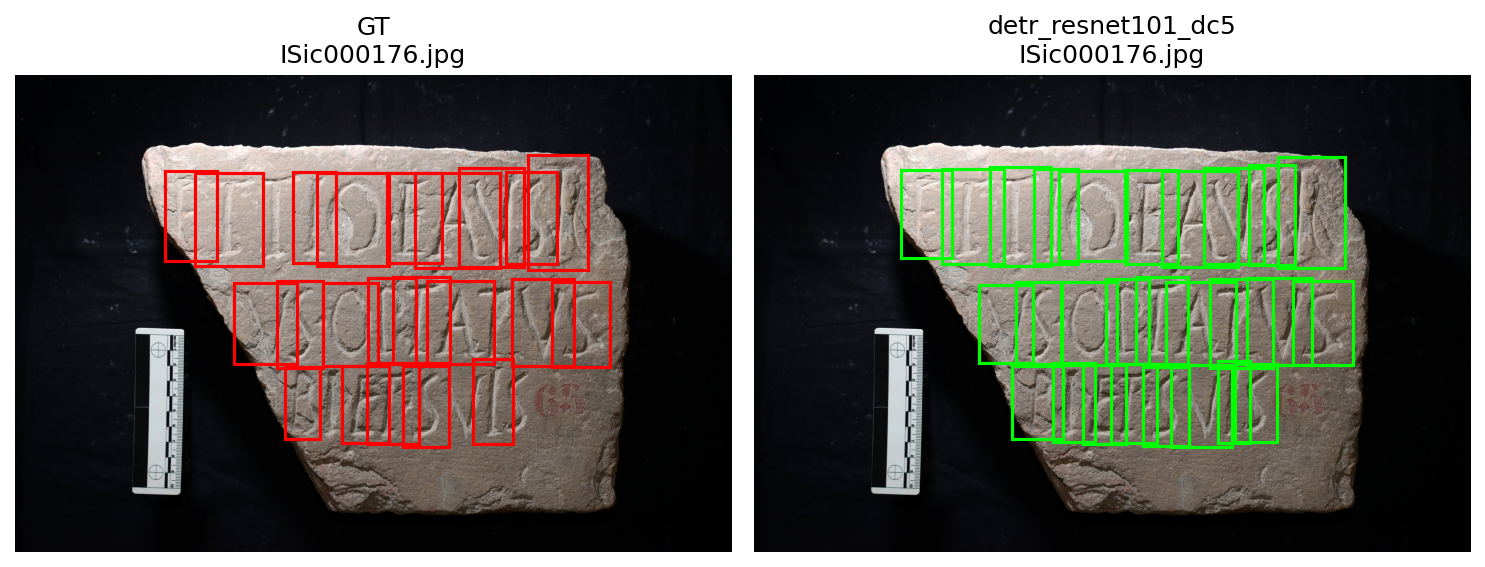}
    \end{subfigure}
    \vspace{0.3cm}
    \begin{subfigure}{0.50\textwidth}
        \centering
        \includegraphics[width=\linewidth]{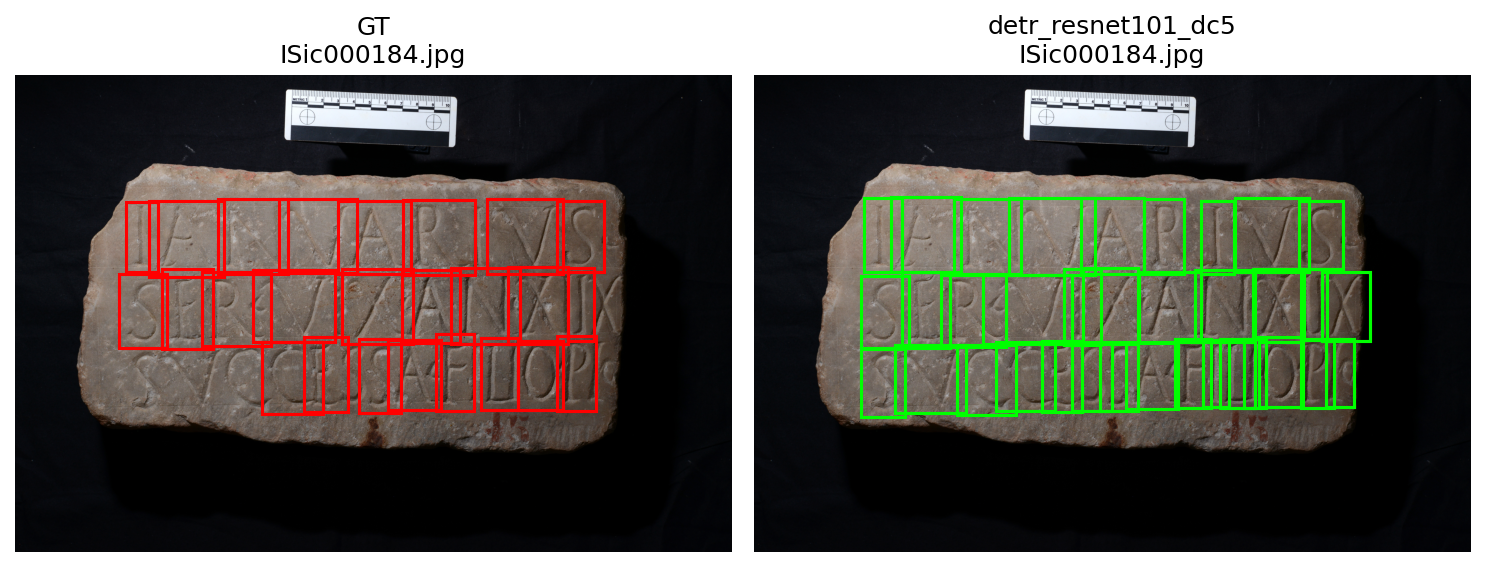}
    \end{subfigure}
    \vspace{0.3cm}
    \begin{subfigure}{0.50\textwidth}
        \centering
        \includegraphics[width=\linewidth]{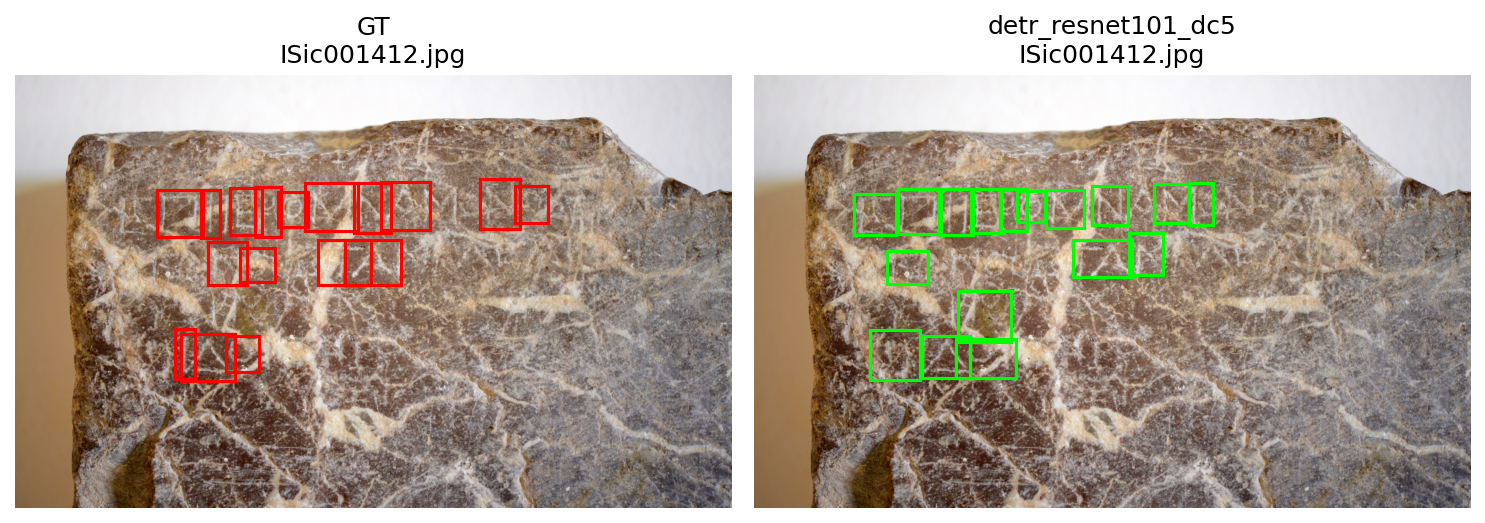}
    \end{subfigure}
    \caption{Character position detection task outputs using the model  detr\_resnet101\_dc5. Left: ground truth, right: model outputs. Second batch of validation set.}
    \label{fig:outputs_char_pos2}
\end{figure}

\begin{figure}[htp!]
    \centering
    \begin{subfigure}{0.50\textwidth}
        \centering
        \includegraphics[width=\linewidth]{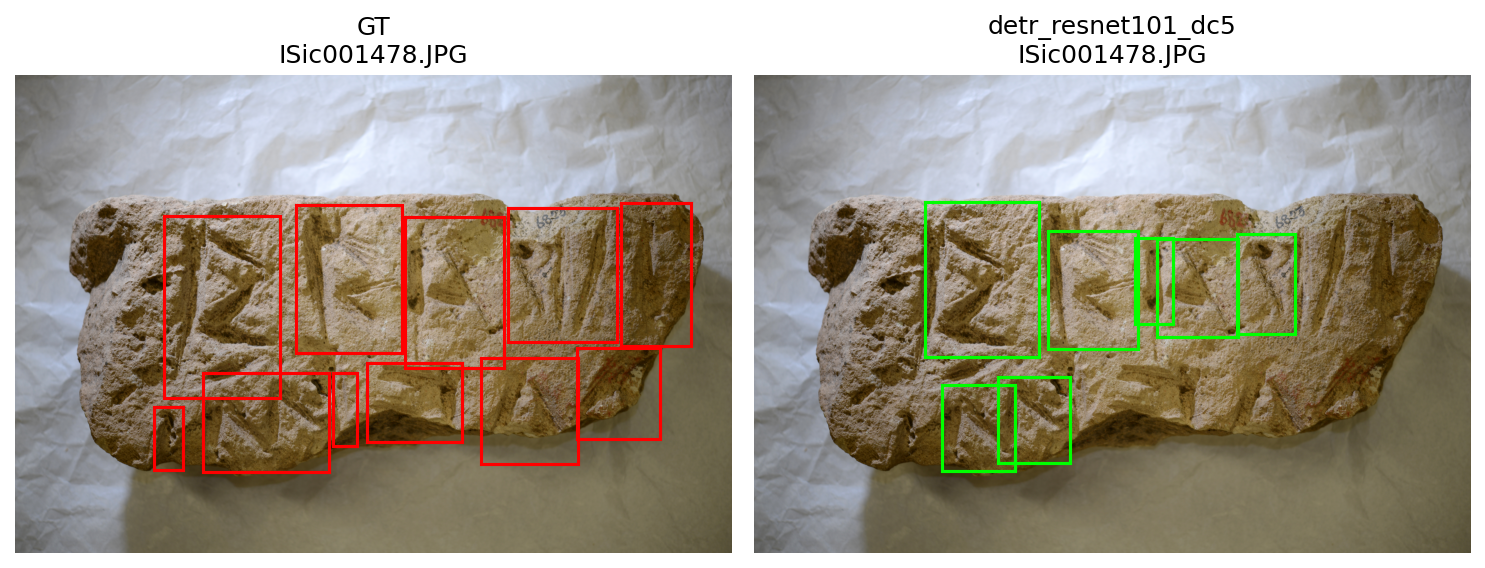}
    \end{subfigure}
    \vspace{0.3cm}
    \begin{subfigure}{0.50\textwidth}
        \centering
        \includegraphics[width=\linewidth]{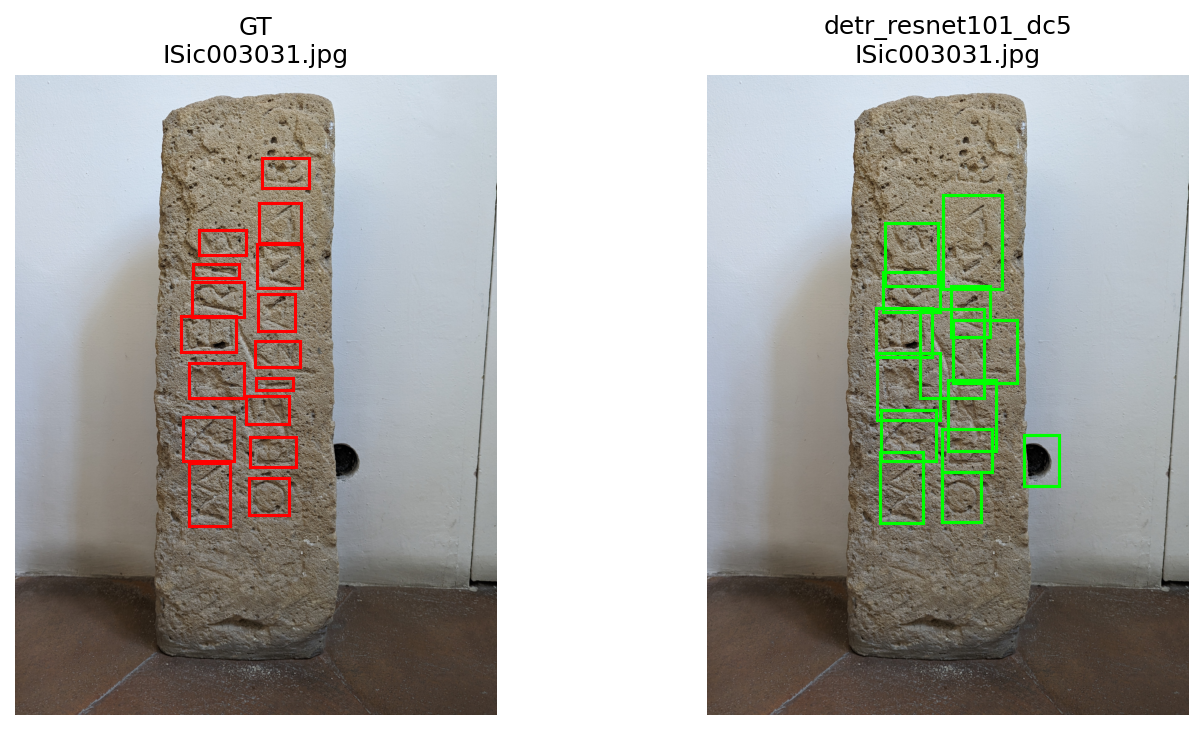}
    \end{subfigure}
    \vspace{0.3cm}
    \begin{subfigure}{0.50\textwidth}
        \centering
        \includegraphics[width=\linewidth]{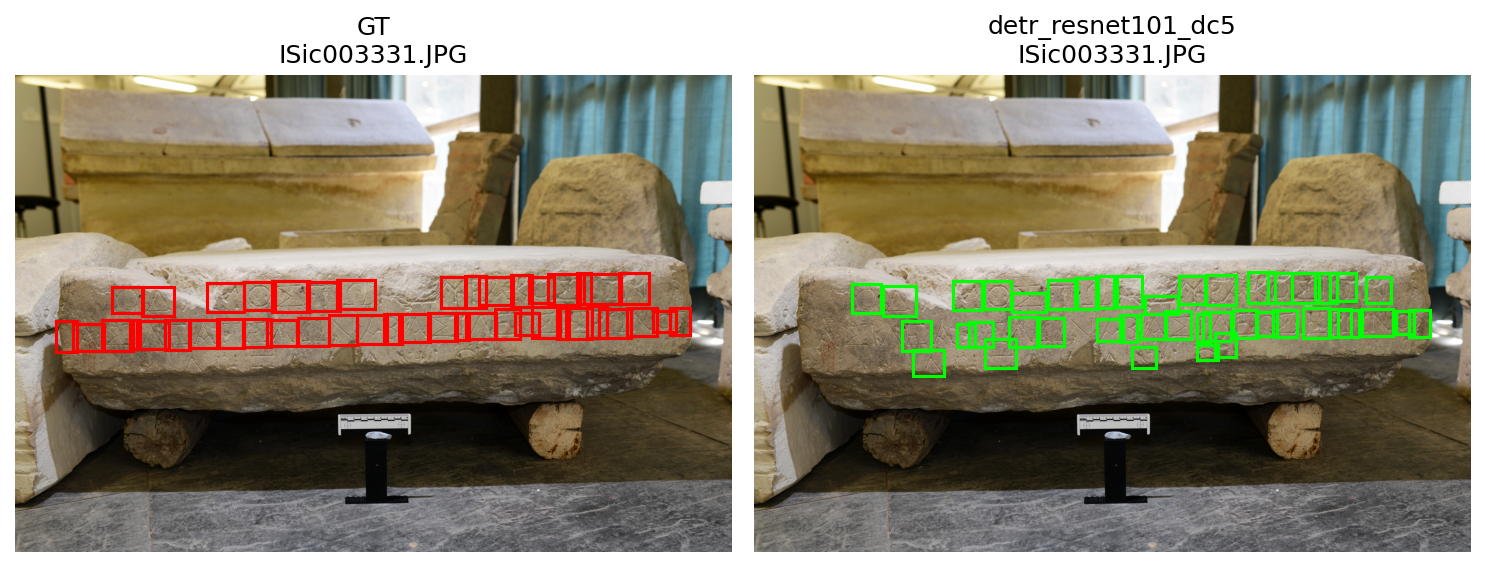}
    \end{subfigure}
    \vspace{0.3cm}
    \begin{subfigure}{0.50\textwidth}
        \centering
        \includegraphics[width=\linewidth]{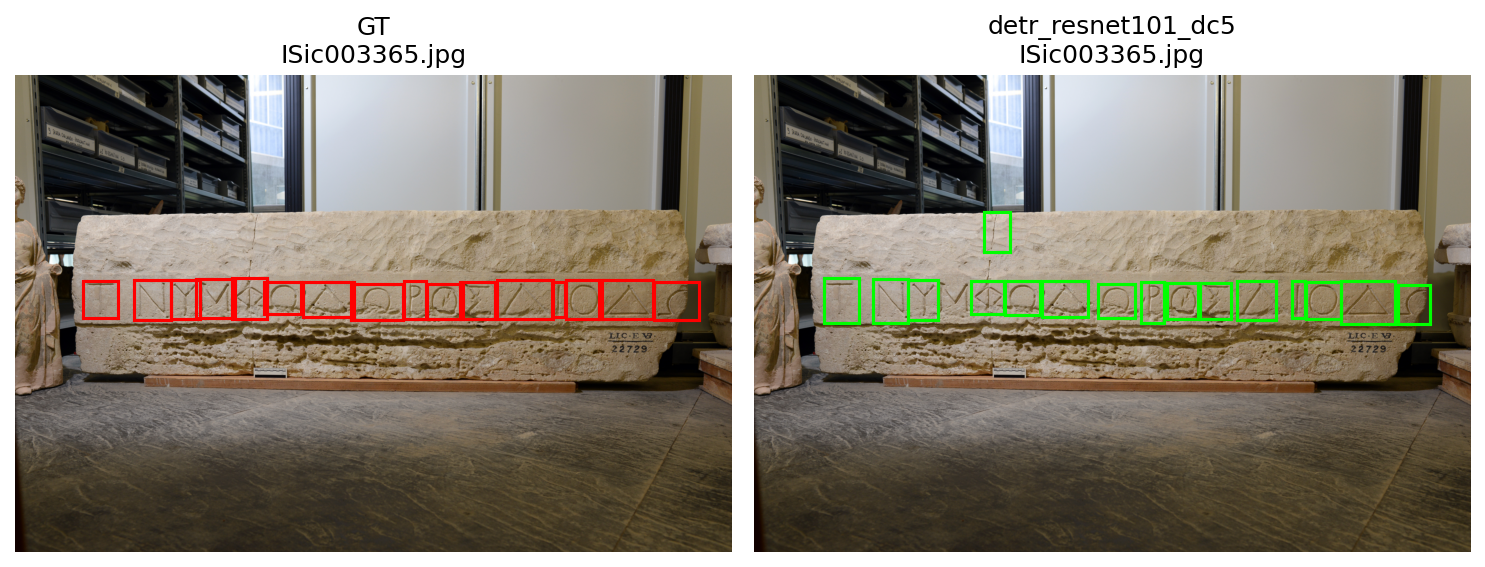}
    \end{subfigure}
    \caption{Character position detection task outputs using the model  detr\_resnet101\_dc5. Left: ground truth, right: model outputs. Third batch of validation set.}
    \label{fig:outputs_char_pos3}
\end{figure}

\begin{figure}[htp!]
    \centering
    \begin{subfigure}{0.50\textwidth}
        \centering
        \includegraphics[width=\linewidth]{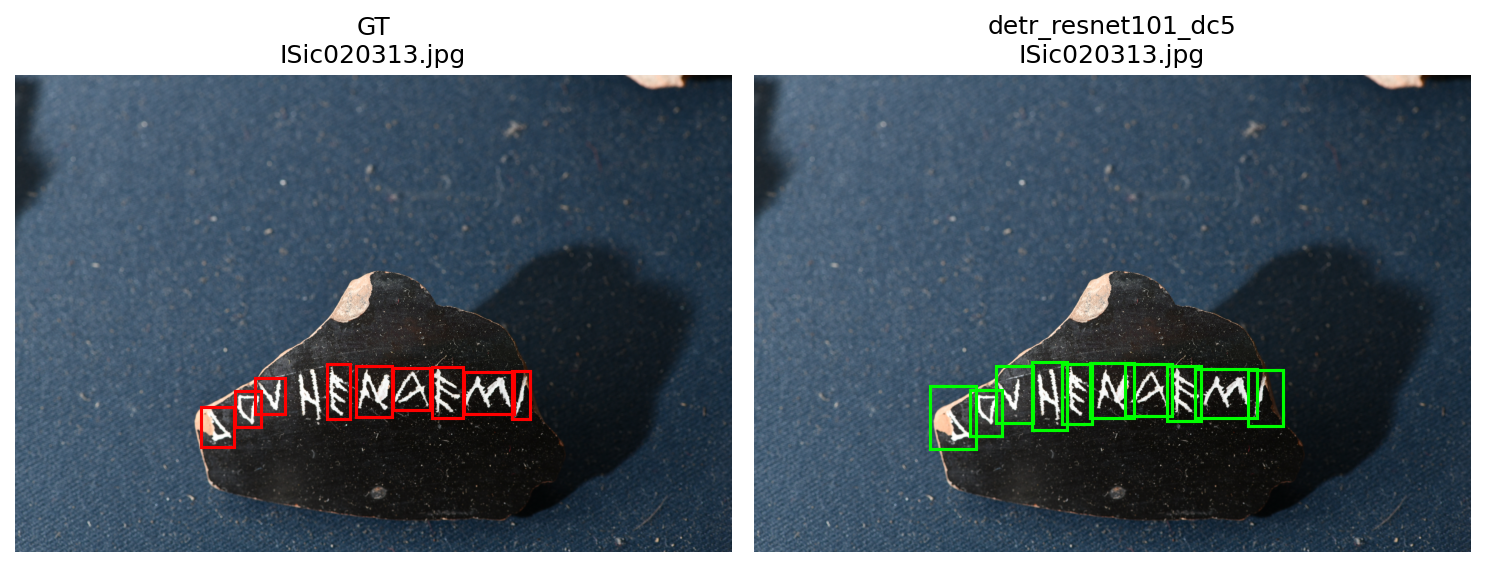}
    \end{subfigure}
    \vspace{0.3cm}
    \begin{subfigure}{0.50\textwidth}
        \centering
        \includegraphics[width=\linewidth]{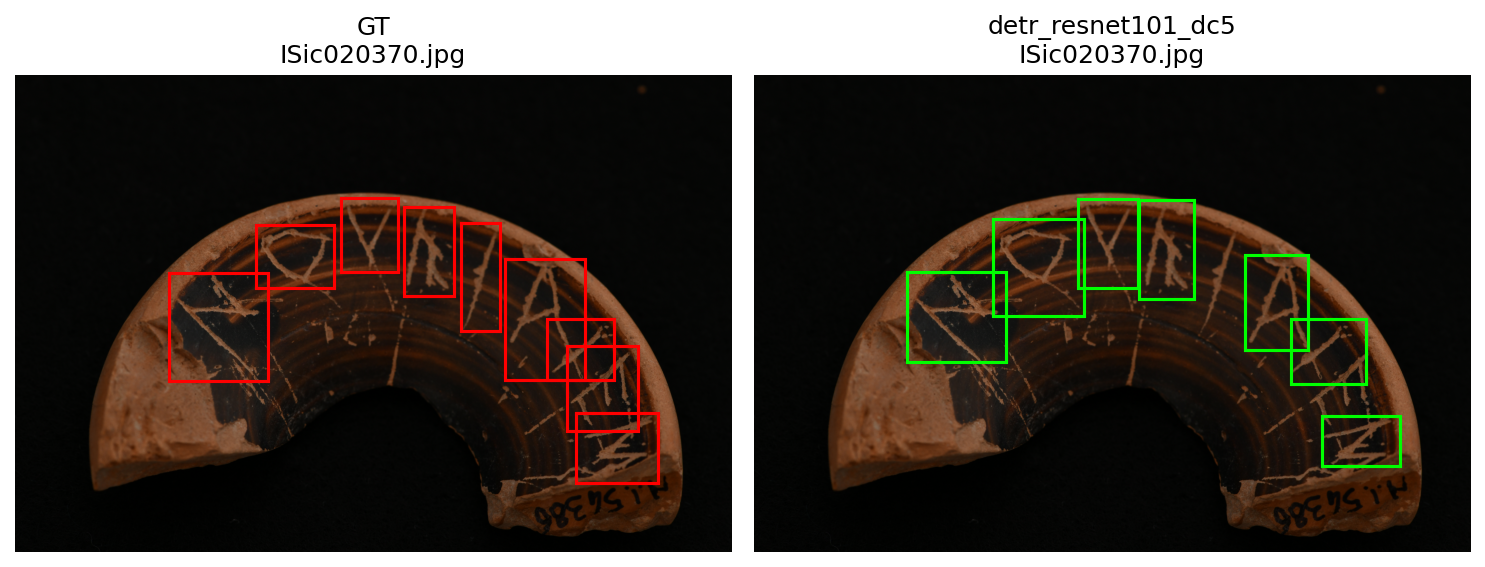}
    \end{subfigure}
    \caption{Character position detection task outputs using the model  detr\_resnet101\_dc5. Left: ground truth, right: model outputs. Fourth batch of validation set.}
    \label{fig:outputs_char_pos4}
\end{figure}

Figures \ref{fig:outputs_char_pos2} to \ref{fig:outputs_char_pos4} show the characters detected by detr\_resnet101\allowbreak\_dc5 compared to the ground truth annotations in some of the validation set images, for the character position detection task results presented in Section \ref{results_pos}.

\section{Confusion matrices}\label{append_conf}

\begin{figure}[htp!]
    \centering
    \begin{subfigure}{0.50\textwidth}
        \centering
        \includegraphics[width=\linewidth]{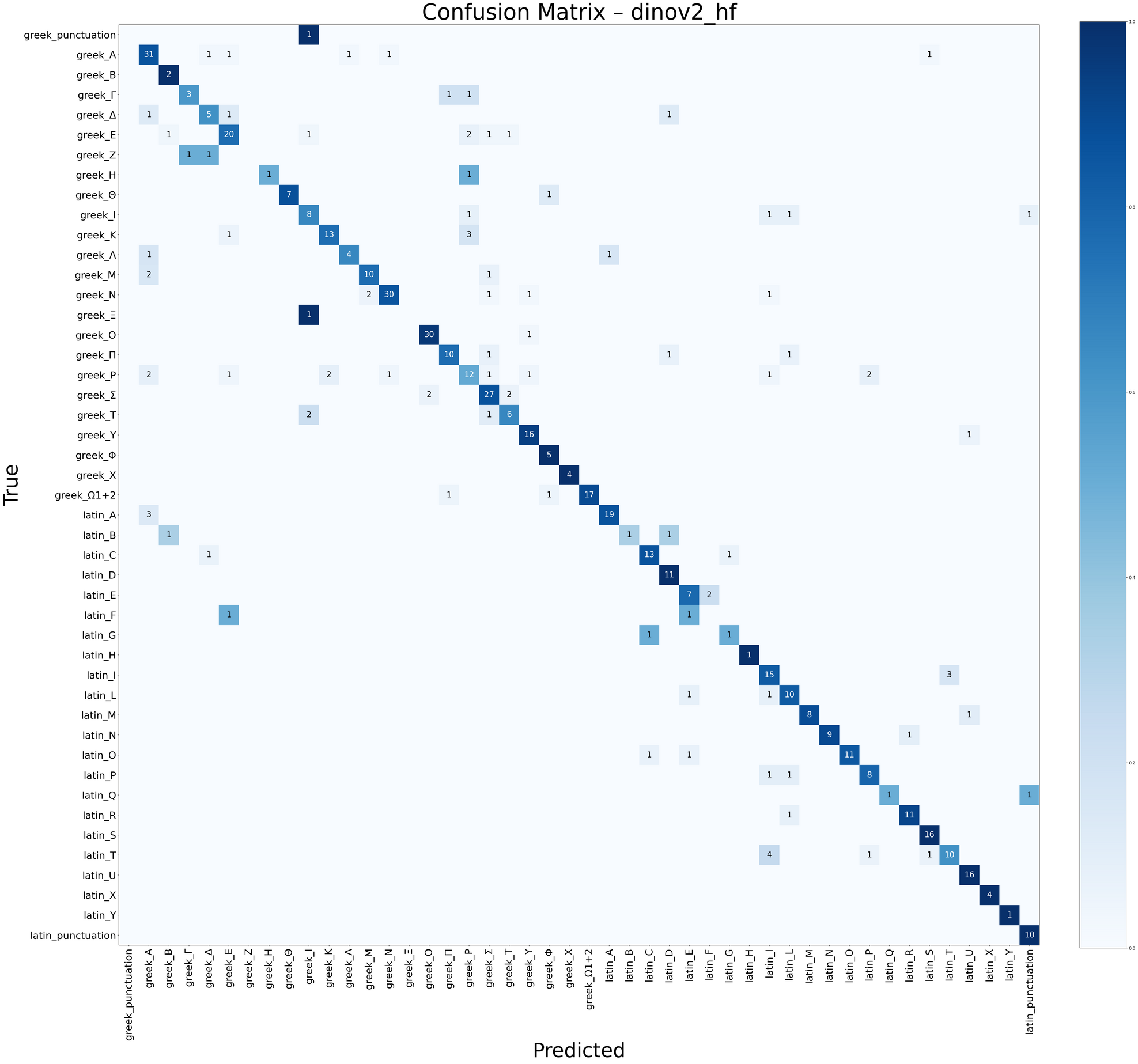}
    \end{subfigure}
    \vspace{0.3cm}
    \begin{subfigure}{0.50\textwidth}
        \centering
        \includegraphics[width=\linewidth]{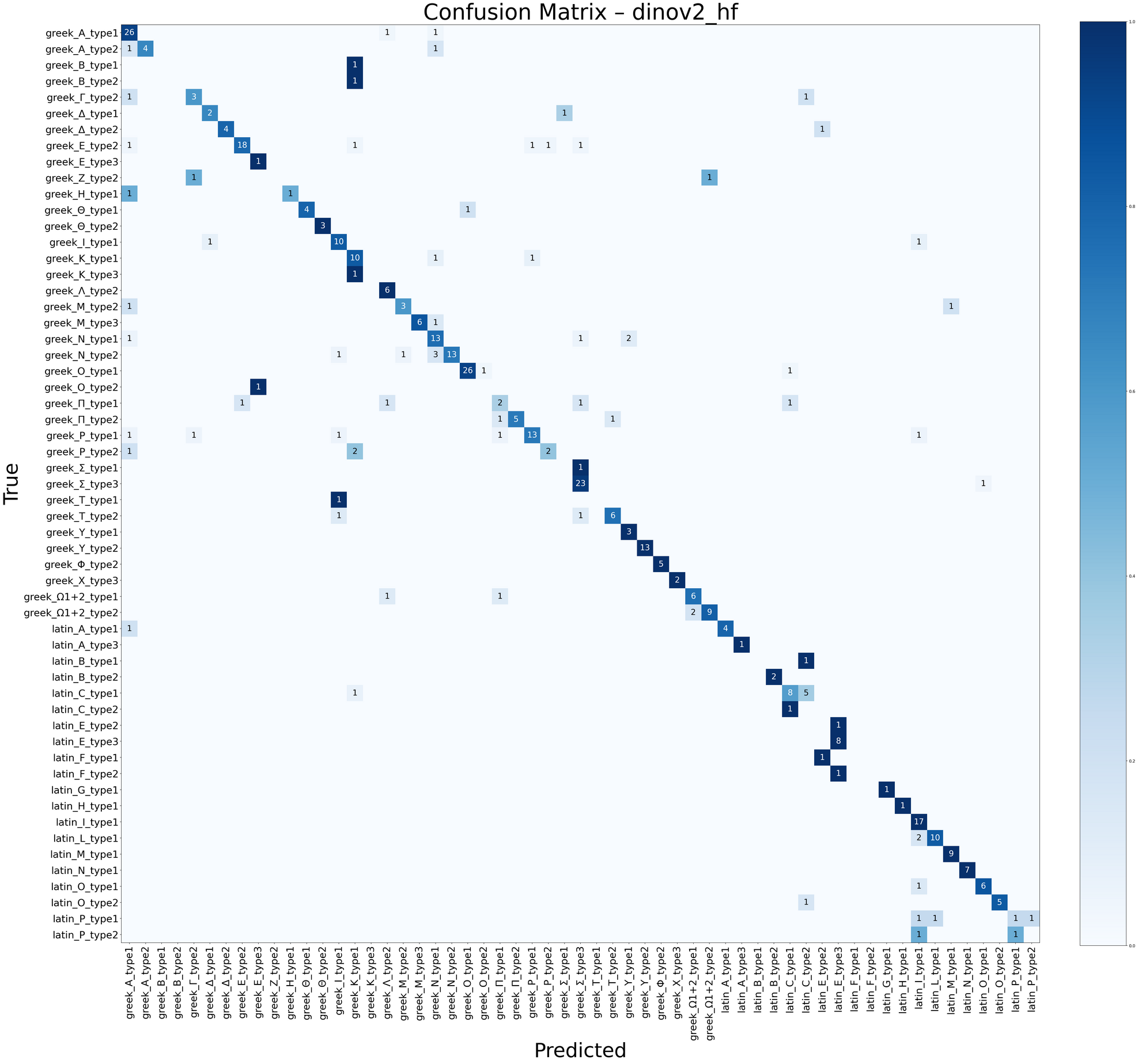}
    \end{subfigure}
    \caption{Confusion matrices for the character classification task using the model  dinov2\_hf. Top: ``Character'' classes, 46 classes. Bottom: ``Character\_TypeA'' classes. 57 classes.}
    \label{fig:conf_1}
\end{figure}

\begin{figure}[htp!]
    \centering
    \begin{subfigure}{0.50\textwidth}
        \centering
        \includegraphics[width=\linewidth]{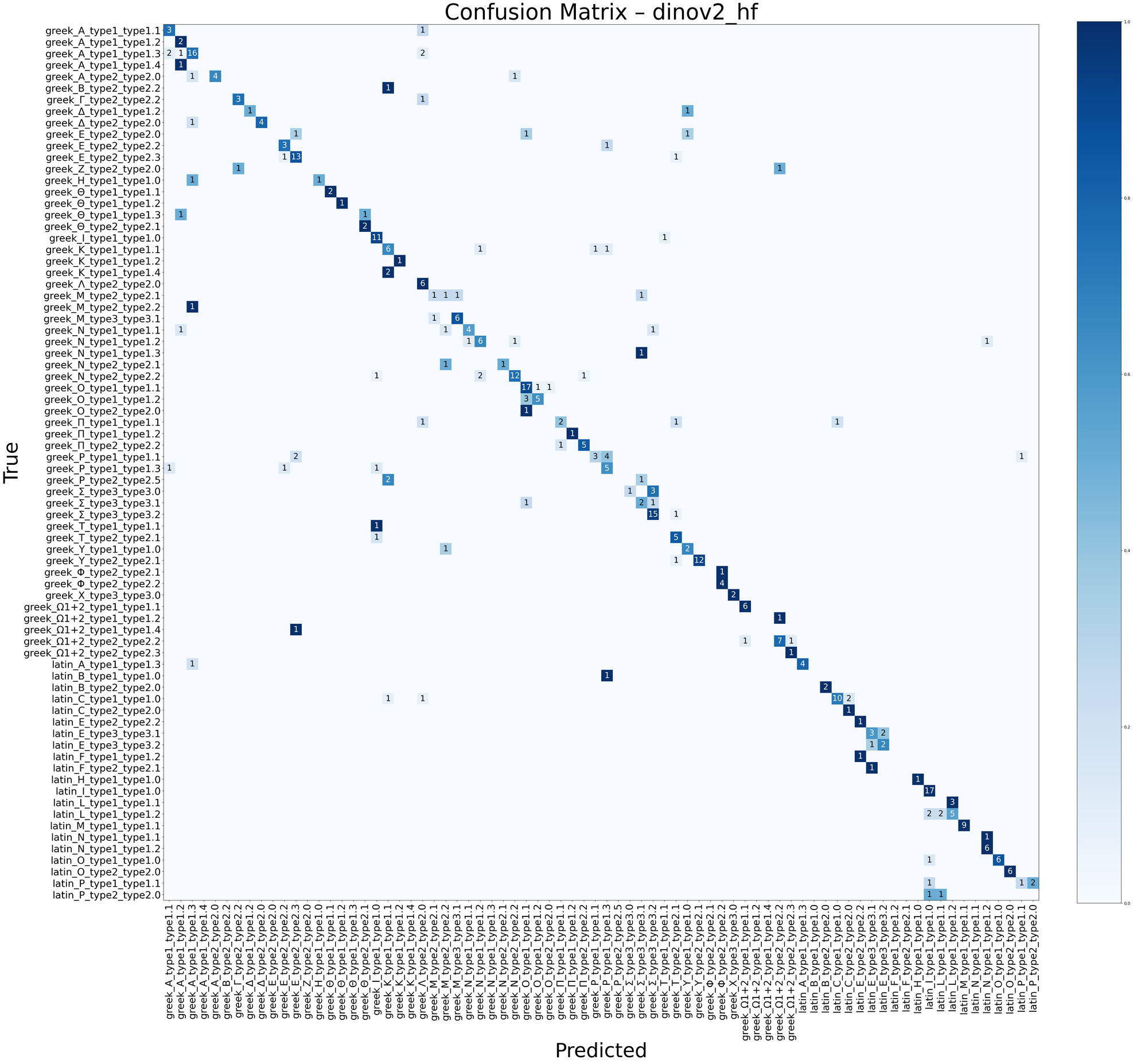}
    \end{subfigure}
    \vspace{0.3cm}
    \begin{subfigure}{0.50\textwidth}
        \centering
        \includegraphics[width=\linewidth]{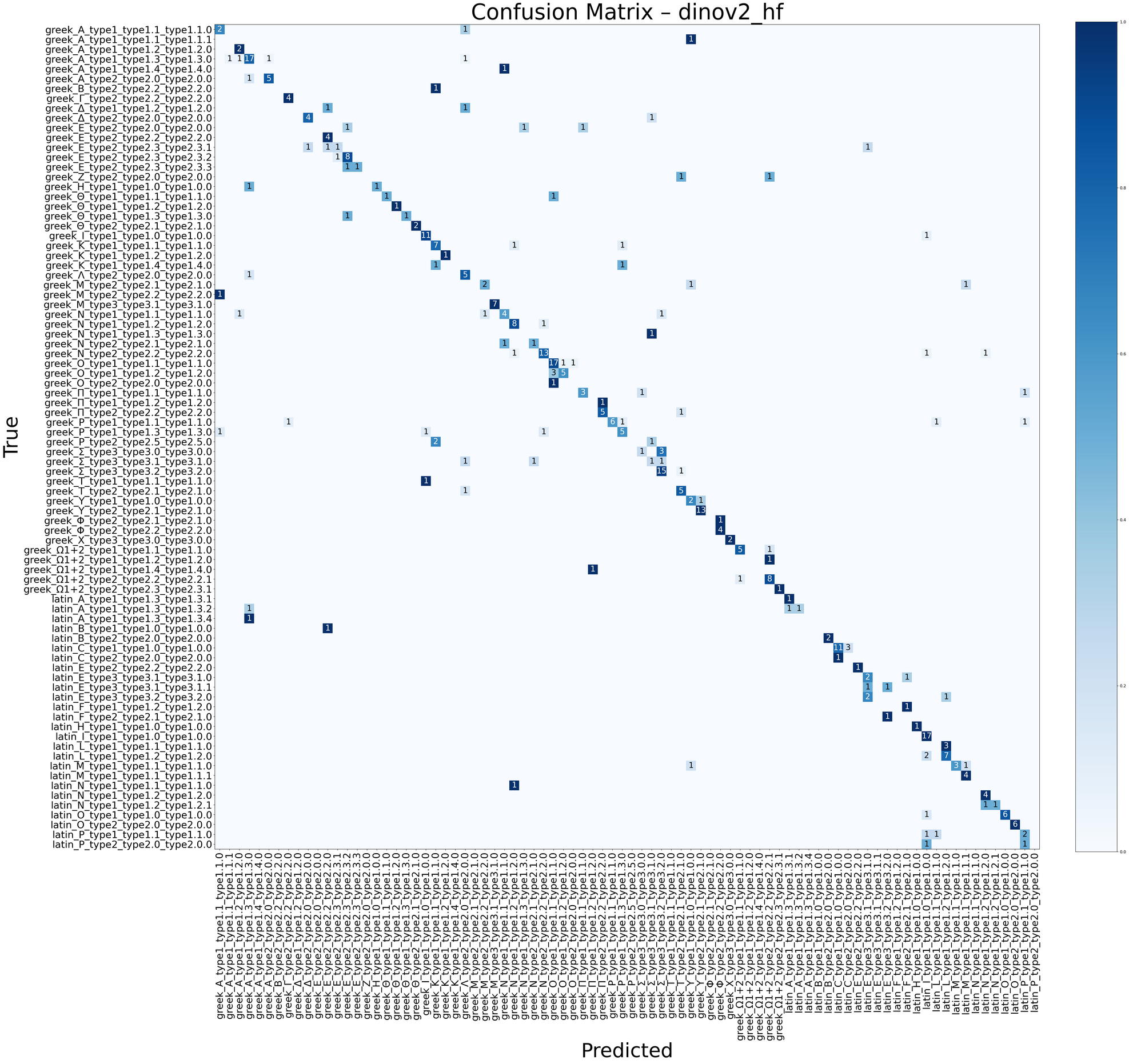}
    \end{subfigure}
    \caption{Confusion matrices for the character classification task using the model  dinov2\_hf. Top: ``Character\_TypeB''. 76 classes. Bottom: ``Character\_TypeC'' classes. 84 classes}
    \label{fig:conf_2}
\end{figure}

Figures \ref{fig:conf_1} and \ref{fig:conf_2} present the confusion matrices for the dinov2\_hf model for the four experiments described in Section \ref{results_class}. The axes show the classes of each experiment, with the Y axis being the true results, and the X axis the predicted results by the model. The number in each cell indicates how many validation images are in that case. The ideal scenario would be having numbers only in the diagonal of the matrix, meaning that the predicted and the true class coincide. The off-diagonal numbers help us to identify which classes are misled. However, in these plots, we can see that the off-diagonal cases mostly contain one or two images. This does not show enough consistent patterns to identify problematic scenarios.

\bibliographystyle{IEEEtranN}
\bibliography{biblio}

\begin{IEEEbiographynophoto}{Miguel Arana-Catania} is a Senior Research Software Engineer at the University of Oxford, specialising in artificial intelligence and machine learning. He has experience as a researcher in machine learning at the Alan Turing Institute and the University of Warwick, where he focused on NLP techniques in a social domain, and at Cranfield University, where he applied reinforcement learning, computer vision and causal machine learning techniques in the aerospace domain. Miguel holds a PhD in theoretical physics from the Autonomous University of Madrid.
\end{IEEEbiographynophoto}

\begin{IEEEbiographynophoto}{Simona Stoyanova} has a background in Classics and Digital Humanities. Worked in Digital Classics for more than ten years, primarily on epigraphic documents and other ancient and medieval primary sources. Projects include Inscriptions of Roman Cyrenaica and IOSPE: Ancient Inscriptions of the Northern Black Sea (KCL), the Open Greek and Latin as part of the Perseus Digital Library (Leipzig), the ERC project LatinNow (Nottingham). Leading the palaeography research module on the ERC Crossreads project. 

Co-author of the EpiDoc Guidelines (http://www.stoa.org/epidoc/gl/latest/) and stylesheets. 

Co-developer of the Crossreads Digital Palaeography Environment (Version 1.0.0) [Computer software].
\end{IEEEbiographynophoto}

\begin{IEEEbiographynophoto}{Jonathan R.W. Prag} is both a historian and a digital humanist. As a historian he works on the imperial expansion of the Roman Republic in the last four centuries BCE, and the western Mediterranean, with a particular focus on the island of Sicily. He is particularly interested in the use of epigraphic evidence (ancient inscriptions), and directs the I.Sicily project to build a comprehensive digital corpus of all the inscriptions from ancient Sicily.

Professor Prag is pioneering both the application of digital methods to the study of ancient inscriptions and the multi-disciplinary study of inscriptions, including linguistics and archaeometry. He is currently leading the FAIR Epigraphy project to develop Linked Open Data methodologies for epigraphic data, and has collaborated on a series of projects with Google DeepMind to develop AI models for the study of ancient inscriptions.
\end{IEEEbiographynophoto}

\EOD

\end{document}